\documentclass[11pt,a4paper]{article}
\usepackage{simate}
\usepackage{array}
\usepackage{colortbl}
\usepackage[shortlabels]{enumitem}
\usepackage[capitalize,noabbrev]{cleveref}

\hypersetup{
  pdftitle={TouchMeter: Grounding Robotic Reward Models in Physical Interaction Events},
  pdfauthor={Zijian Wu, Mazeyu Ji, Yuelei Li, Xinglei Yu, Qiming Qiu, Zhongyuan Bao, Shengzhe Gan, Haowen Gong, Xun Cao, Hao Zhu, Fangneng Zhan}
}

\colorlet{caTableBlue}{simateprimary!9}

\makeatletter
\renewcommand\paragraph{\@startsection{paragraph}{4}{\z@}%
  {4pt \@plus 1.5pt \@minus 1pt}%
  {-0.75em}%
  {\normalfont\normalsize\bfseries}}
\makeatother

\makeatletter
\g@addto@macro{\UrlBreaks}{\UrlOrds\do\/\do-\do_\do.\do=\do?\do&\do0\do1\do2\do3\do4\do5\do6\do7\do8\do9\do a\do b\do c\do d\do e\do f\do g\do h\do i\do j\do k\do l\do m\do n\do o\do p\do q\do r\do s\do t\do u\do v\do w\do x\do y\do z\do A\do B\do C\do D\do E\do F\do G\do H\do I\do J\do K\do L\do M\do N\do O\do P\do Q\do R\do S\do T\do U\do V\do W\do X\do Y\do Z}
\newcommand{\FloatBarrier}{\par\ifx\@deferlist\@empty\else\clearpage\fi}
\makeatother

\DeclareRobustCommand{\MailIcon}{%
  \tikz[baseline=-0.08ex,line cap=round,line join=round]{%
    \draw[line width=0.45pt,rounded corners=0.12ex] (0,0) rectangle (1.45ex,0.98ex);
    \draw[line width=0.45pt] (0.06ex,0.92ex) -- (0.725ex,0.42ex) -- (1.39ex,0.92ex);
  }%
}

\newcommand{\PaperTitle}{TouchMeter: Grounding Robotic Reward\\Models in Physical Interaction Events}
\newcommand{\PaperAuthors}{%
Zijian~Wu\textsuperscript{1,2,*}\quad
Mazeyu~Ji\textsuperscript{2,*,$\dagger$}\quad
Yuelei~Li\textsuperscript{3}\quad
Xinglei~Yu\textsuperscript{4,2}\\
Qiming~Qiu\textsuperscript{4,2}\quad
Zhongyuan~Bao\textsuperscript{4}\quad
Shengzhe~Gan\textsuperscript{5,2}\quad
Haowen~Gong\textsuperscript{6,2}\\
Xun~Cao\textsuperscript{1}\quad
Hao~Zhu\textsuperscript{1}\quad
Fangneng~Zhan\textsuperscript{7,2,\MailIcon}}
\newcommand{\PaperAffiliations}{%
\textsuperscript{1}NJU\quad
\textsuperscript{2}SIMATE\quad
\textsuperscript{3}Caltech\quad
\textsuperscript{4}FDU\quad
\textsuperscript{5}SUSTech\quad
\textsuperscript{6}SJTU\quad
\textsuperscript{7}HKUST}
\newcommand{\PaperAuthorNotes}{%
\textsuperscript{*}Equal contribution.\qquad
\textsuperscript{$\dagger$}Project lead.\qquad
\textsuperscript{\MailIcon}Corresponding author.}
\newcommand{\PaperEmail}{fnzhan@ust.hk}
\newcommand{\PaperHomepage}{https://zijian-wu.github.io/TouchMeter/}
\newcommand{\PaperAbstract}{%
Robotic reward models replace task-specific hand-crafted rewards by estimating manipulation progress from observations, providing dense feedback for reinforcement learning, trajectory ranking, demonstration filtering, and failure detection. However, existing vision-language reward models typically train on coarse temporal or terminal labels that leave intermediate physical interactions unsupervised, causing RGB-only estimators to conflate elapsed arm motion with genuine goal progress and miss low-motion contact milestones. We present \textbf{TouchMeter}, an event-aware reward model that grounds instruction-conditioned task progress in physical interaction events. We curate 3.84M manipulation records with structured video descriptions, 1.50M event-indexed records, and 5.3M multimodal pretraining windows, extracting interaction keyframes from optical tactile changes when available and normalized gripper transitions otherwise. Through modality-subset pretraining over visual, tactile, and gripper-state streams, our \textbf{Tactile Bridge Encoder (TBE)} captures fine contact physics with touch while preserving an interaction-grounded visual branch for RGB-only inference. Built on a 4B multimodal backbone, TouchMeter fuses frozen TBE tokens with visual history to jointly predict task progress, interaction keyframes, and next-event countdowns. Frozen TBE leads all five tactile perception metrics and UniVTAC policy transfer; under RGB-only inference, TouchMeter attains 0.95 OOD VOC-last and 0.74 OOD Kendall's $\tau_a$ on RBM-EVAL and 90.77\% Top-1 accuracy on language--video matching, while optical tactile cues yield 3.0--3.8$\times$ stronger low-motion grasp gains and consistent offline and online policy improvements on LIBERO and UniVTAC. We will release our models, code, and datasets to support future contact-aware robotic reward modeling.}

\begin{document}
\MakeSimateTitle
\noindent\begin{minipage}{\linewidth}
\centering
\captionsetup{type=figure,skip=3pt}
\includegraphics[width=0.95\linewidth]{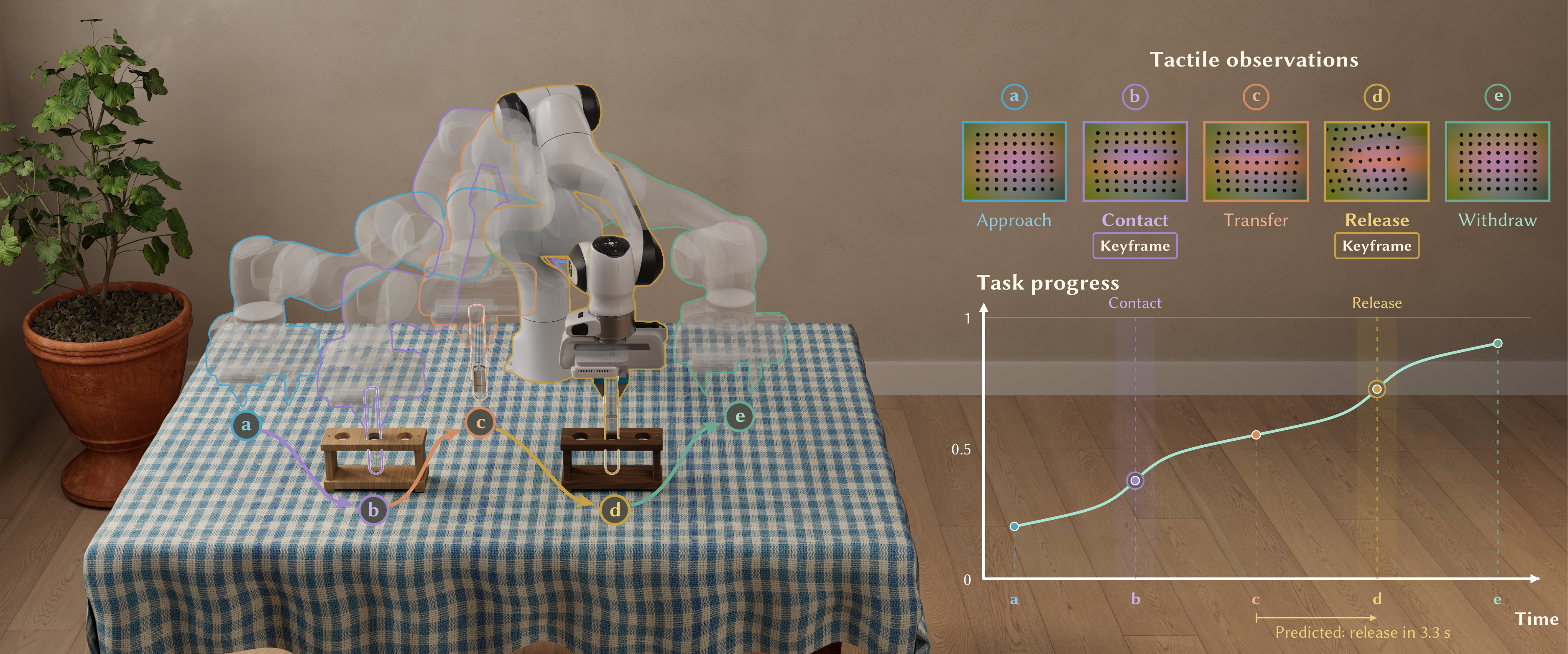}
\caption{\textbf{TouchMeter grounds task progress in physical interaction events.}
Five stages ({\setlength{\fboxsep}{1pt}\colorbox[RGB]{213,235,244}{a}} to {\setlength{\fboxsep}{1pt}\colorbox[RGB]{212,235,222}{e}}) of a tube-transfer task (left) align with optical tactile deformation patterns (top right), where {\setlength{\fboxsep}{1pt}\colorbox[RGB]{220,210,238}{contact (b)}} and {\setlength{\fboxsep}{1pt}\colorbox[RGB]{247,229,171}{release (d)}} mark interaction keyframes.
Given the task instruction and observation history, TouchMeter jointly estimates normalized task progress (P), localizes interaction events (K), and predicts the time remaining until the next interaction event (D); for example, at stage~c it predicts that the upcoming release event at stage~d will occur in 3.3\,s (bottom right).}
\label{fig:teaser}
\end{minipage}

\clearpage
\tableofcontents
\clearpage

\section{Introduction}
\label{sec:intro}

Instruction-conditioned task-progress models estimate how much of a specified robotic manipulation task has been accomplished from an observation history, supplying dense feedback for reinforcement learning, best-of-$N$ trajectory ranking, demonstration filtering, and online failure detection. Recent vision-language reward and value models have made substantial progress toward general-purpose robotic evaluation: Robometer~\citep{liang2026robometer} jointly learns normalized progress and success via trajectory-level comparisons, while RynnValue~\citep{huang2026rynnvalue} predicts temporal distance to completion and inter-frame displacement. However, supervising reward models exclusively through coarse temporal positions, trajectory rankings, or terminal outcomes over RGB video leaves the occurrence and timing of intermediate physical interactions unsupervised. Without explicit interaction grounding, vision-only progress estimators frequently conflate elapsed arm motion with actual goal advancement, escalating prematurely during pre-contact approach, remaining high after missed grasps or slips, and failing to register fine contact transitions when visual displacement is minimal.

Physical manipulation is structured around discrete \emph{interaction events}, such as contact onset, grasp securing, placement release, and slip, which anchor local state changes whose meaning depends on task context. On its own, an interaction event is semantically ambiguous: contact loss can indicate either goal-aligned release at a target or an accidental drop during transport, and a gripper closing in free space marks a kinematic transition without securing the object. Accurate progress estimation therefore requires coupling local physical interaction evidence with instruction-conditioned observation history. Scaling such contact-aware reward modeling, however, faces a severe sensing asymmetry: optical tactile sensors cover only a limited subset of manipulation corpora and embodiments, and many downstream benchmarks and deployment platforms provide only visual observations at inference time.

To resolve both limitations, we introduce \emph{TouchMeter} (\cref{fig:teaser}), an event-aware task-progress and reward model that bridges contact-rich physical sensing with scalable RGB deployment. At the data level (\cref{sec:dataset}), we curate the TouchMeter corpus of 3.84M video and trajectory-segment records alongside 5.3M multimodal pretraining windows drawn from real-robot, simulated, egocentric human, and visuo-tactile datasets (\cref{fig:data-bench}). To derive consistent event supervision across heterogeneous sensor configurations, we introduce a \emph{shared event supervision framework}: interaction keyframes are extracted from frame-to-frame optical tactile changes wherever tactile streams are available and from normalized gripper-aperture transitions otherwise. This pipeline yields 1.50M event-indexed records while tracking sensor-coverage masks so that missing sensors are never misinterpreted as non-events. In parallel, structured video annotations across the corpus supply ordered action descriptions, instruction-match judgments, and completion labels.

At the modeling level (\cref{sec:method}), TouchMeter decouples modality-flexible interaction representation learning from instruction-conditioned temporal reasoning. First, we pretrain the \underline{T}actile \underline{B}ridge \underline{E}ncoder (TBE) on visual, optical tactile, and gripper-state windows using modality-subset training combined with masked reconstruction, physical readout, action classification, semantic alignment, and action-conditioned future prediction. Because TBE learns dense spatio-temporal interaction representations aligned with contact mechanics and gripper transitions during pretraining, it encodes detailed physical contact signals whenever tactile hardware is present while still providing an interaction-grounded visual branch under RGB-only inference. Second, TouchMeter injects frozen TBE tokens into a causal Qwen3.5-4B backbone alongside task instructions and visual history, attaching three per-frame query branches that jointly estimate normalized task progress (P), localize interaction keyframes (K), and forecast continuous time-to-next-event countdowns (D), complemented by auxiliary structured video-analysis language supervision. The K and D heads supervise physical interaction timing, while the P head produces scalar progress estimates for downstream reward computation in a single forward pass.

We validate TouchMeter through both system-level benchmarks against publicly released 4B and 8B reward models and controlled within-architecture ablations under identical training data (\cref{sec:benchmarks,sec:ablations-chapter}). Frozen TBE features outperform prior tactile encoders across all five perception metrics on Touch and Go~\citep{yang2022touchandgo}, TacBench~\citep{higuera2024sparsh}, and ToucHD~\citep{feng2026anytouch2}, improving material recognition accuracy by 6.92 percentage points and DIGIT slip F1 by 4.28 percentage points, and achieve the highest mean closed-loop policy success on UniVTAC~\citep{chen2026univtac} at 61.76\%. Under visual-only inference on RBM-EVAL~\citep{liang2026robometer}, TouchMeter achieves the strongest temporal correlation and reaches an average OOD Kendall's $\tau_a$ of 0.74, outperforming 4B and 8B baselines, while attaining 90.77\% Top-1 accuracy on language--video matching, which is 25.81 percentage points above RynnValue-4B. Controlled ablations further confirm that TBE features, keyframe and countdown supervision, and auxiliary language supervision each contribute consistently to out-of-distribution generalization. Diagnostic analyses show that K localizes physical contact onset within 0--1 frames, D tracks continuous sawtooth countdowns across gripper transitions, and optical tactile conditioning yields 3.0--3.8$\times$ stronger progress gains during low-motion grasps. Finally, using TouchMeter progress predictions as rewards consistently improves offline and online policy steering on LIBERO~\citep{liu2023libero} and UniVTAC.

Our main contributions are summarized as follows:
\begin{itemize}[leftmargin=*,itemsep=2pt,topsep=2pt]
  \item \textbf{TouchMeter dataset and shared event supervision:} We curate a unified manipulation corpus with structured video descriptions, physical event indices, and multimodal pretraining windows, paired with a sensor-agnostic event construction pipeline that bridges optical tactile changes and gripper-aperture transitions.
  \item \textbf{Tactile Bridge Encoder:} We design a modality-flexible interaction encoder that learns transferable representations across tactile perception and visuo-tactile manipulation tasks while retaining an interaction-grounded visual pathway for RGB-only reward estimation.
  \item \textbf{Event-aware reward modeling:} We introduce a causal multi-head reward model coupling task progress, interaction-event localization, next-event countdown prediction, and structured language supervision, which consistently outperforms strong baselines across progress ranking, instruction grounding, tactile responsiveness, and downstream policy learning.
\end{itemize}

\section{TouchMeter Dataset and Event Supervision}
\label{sec:dataset}

\begin{figure}[htbp]
\centering
\includegraphics[width=\linewidth]{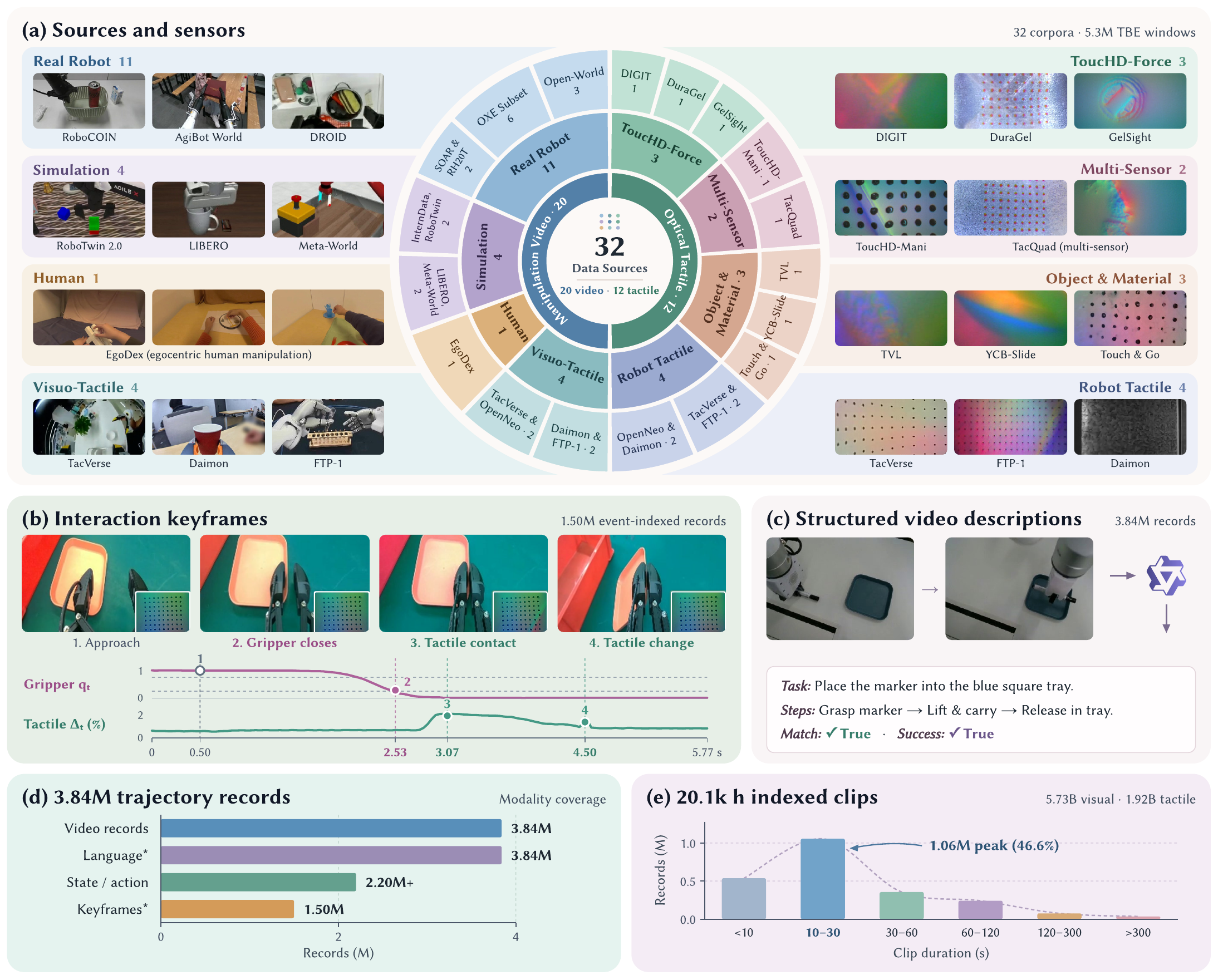}
\caption{\textbf{Overview of the TouchMeter dataset.}
(a)~Composition of 20 manipulation video corpora across four domains and 12 optical tactile streams for TBE pretraining, where four visuo-tactile datasets contribute RGB streams to the video view and tactile streams to the tactile view, paired with representative domain and sensor views.
(b)~Example interaction keyframes extracted from optical tactile deformation ($\Delta_t$) and normalized gripper-aperture hysteresis ($q_t$) across 1.50M event-indexed records.
(c)~Structured video descriptions generated via Qwen3.7-Flash across 3.84M records, pairing ordered sub-steps with orthogonal instruction-match and task-success labels.
(d)~Modality coverage across 3.84M trajectory records, where asterisks (*) mark pipeline-constructed language labels and interaction keyframes.
(e)~Clip-duration distribution over 2.27M indexed clips with physical duration metadata totaling 20.1k hours, spanning 5.73B multi-view visual and 1.92B multi-sensor tactile frame observations.}
\label{fig:data-bench}
\end{figure}

Existing robotic reward and progress datasets, including RoboReward~\citep{lee2026roboreward}, RBM-1M~\citep{liang2026robometer}, Robo-Dopamine~\citep{tan2025robodopamine}, and ProgressLM-45K~\citep{zhang2026progresslm}, provide RGB videos or frame pairs annotated with task completion or trajectory-level preferences, yet omit tactile sensing, synchronized state and action telemetry, and explicit physical interaction timestamps (\cref{tab:dataset-comparison}). To support both modality-flexible interaction representation learning and event-aware progress modeling at scale, we curate the \emph{TouchMeter dataset} as two linked training views (\cref{fig:data-bench}): \textbf{5.3M local multimodal windows} drawn from optical tactile and visuo-tactile manipulation corpora for TBE pretraining, and \textbf{3.84M video and trajectory-segment records} for training TouchMeter.

\subsection{Corpus Scale and Modality Coverage}
\label{sec:data-coverage}

Each record in the 3.84M progress corpus pairs a video or trajectory segment with its task instruction and all available visual, optical tactile, and state/action streams. Within this collection, at least 2.20M records carry verified state/action telemetry, 1.50M carry indexed optical tactile or gripper-state cues for interaction-event construction, and all 3.84M carry structured video descriptions (\cref{fig:data-bench}). Among these records, 2.27M indexed clips provide calibrated physical duration metadata totaling 20.1k hours. These coverage subsets overlap, and each record is counted once per subset.

\begin{table}[htbp]
\centering
\caption{\textbf{Comparison with public robotic progress and reward datasets.}
Feature availability is verified across the checked public releases. TouchMeter pairs 3.84M video and trajectory-segment records with 5.3M local multimodal windows for TBE pretraining.}
\label{tab:dataset-comparison}
\small
\setlength{\tabcolsep}{5.5pt}
\renewcommand{\arraystretch}{1.15}
\begin{tabular}{llccc}
\toprule
\textbf{Dataset} & \textbf{Training Size} & \textbf{Tactile} & \shortstack{\strut\textbf{State /}\\\textbf{Action}} & \shortstack{\strut\textbf{Interaction}\\\textbf{Keyframes}} \\
\midrule
RoboReward~\citep{lee2026roboreward} & 45K video--task pairs & \textcolor[HTML]{B47E82}{$\times$} & \textcolor[HTML]{B47E82}{$\times$} & \textcolor[HTML]{B47E82}{$\times$} \\
RBM-1M~\citep{liang2026robometer} & 1M+ trajectories & \textcolor[HTML]{B47E82}{$\times$} & \textcolor[HTML]{B47E82}{$\times$} & \textcolor[HTML]{B47E82}{$\times$} \\
Robo-Dopamine~\citep{tan2025robodopamine} & 34.6M frame pairs & \textcolor[HTML]{B47E82}{$\times$} & \textcolor[HTML]{B47E82}{$\times$} & \textcolor[HTML]{B47E82}{$\times$} \\
ProgressLM-45K~\citep{zhang2026progresslm} & 45K progress queries & \textcolor[HTML]{B47E82}{$\times$} & \textcolor[HTML]{B47E82}{$\times$} & \textcolor[HTML]{B47E82}{$\times$} \\
\addlinespace[2pt]
\rowcolor{caTableBlue}
\textbf{TouchMeter (Ours)} & \textbf{3.84M trajectory records} & \textcolor[HTML]{448C78}{\textbf{$\checkmark$}} & \textcolor[HTML]{448C78}{\textbf{$\checkmark$}} & \textcolor[HTML]{448C78}{\textbf{$\checkmark$}} \\
\bottomrule
\end{tabular}
\end{table}

Crucially, because real-world robotics datasets differ widely in sensor instrumentation, we track \emph{modality availability} and \emph{event-annotation coverage} explicitly and independently per trajectory. A video-only trajectory still supplies visual progress and language supervision, while its event supervision masks remain inactive. Missing tactile or gripper-state sensors are therefore never treated as negative evidence that no physical interaction occurred, enabling heterogeneous corpora to train seamlessly within a single unified pipeline.

\subsection{Manipulation Video and Optical Tactile Sources}
\label{sec:data-sources}

\begin{figure}[htbp]
  \centering
  \includegraphics[width=0.95\linewidth]{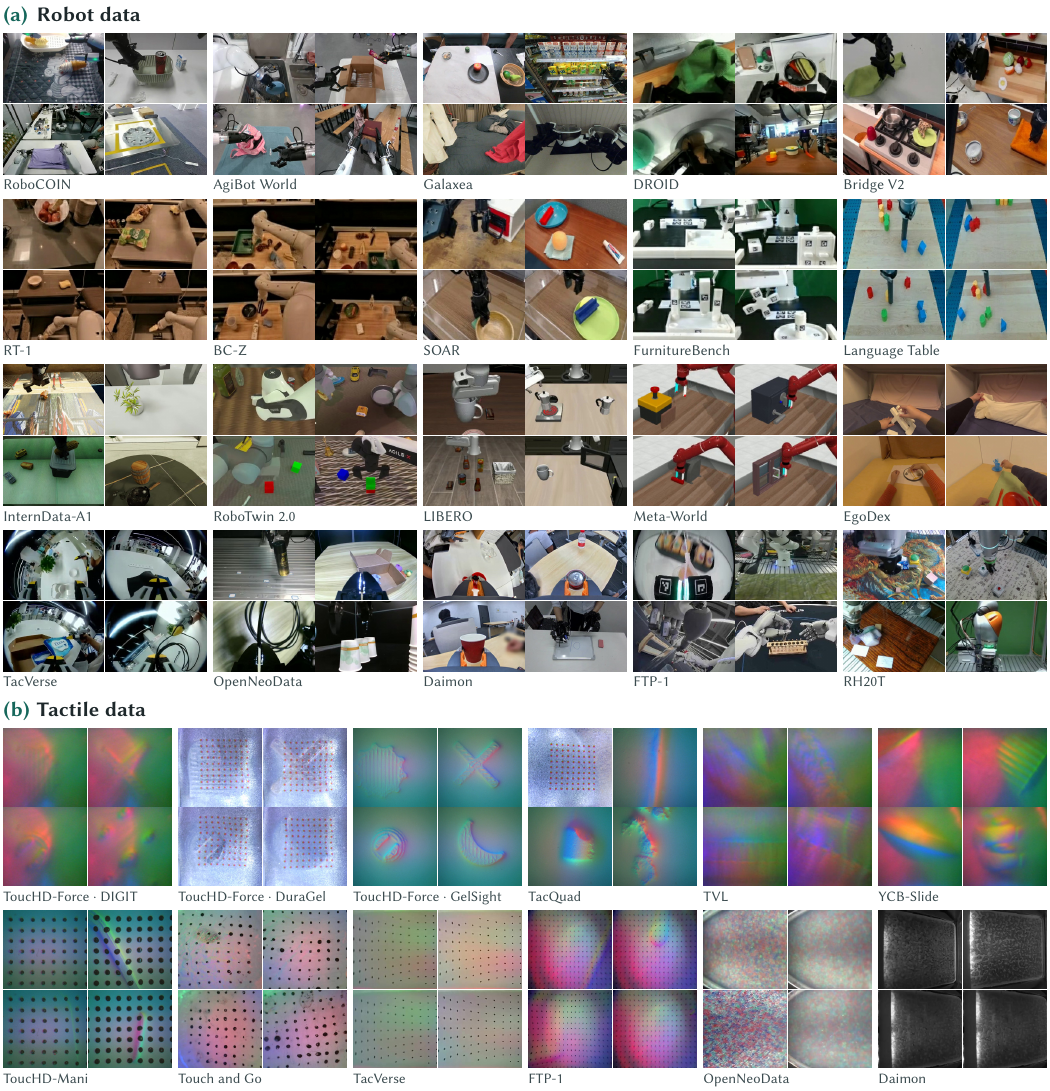}
  \caption{\textbf{TouchMeter data sources.}
  (a) Twenty manipulation video corpora in the progress index spanning real-robot, simulated, visuo-tactile, and EgoDex egocentric human demonstrations (titled ``Robot data'' in the panel header).
  (b) Twelve optical tactile sources used for Tactile Bridge Encoder (TBE) pretraining across diverse sensor hardware.}
  \label{fig:data-sources}
\end{figure}

\paragraph{Manipulation video corpora.}
As illustrated in \cref{fig:data-sources}(a), the progress index aggregates 20 diverse manipulation video sources across four domains:
\emph{(i) real-robot multi-embodiment corpora}, including RoboCOIN~\citep{wu2025robocoin}, AgiBotWorld-Beta~\citep{agibot2025beta}, and the Galaxea Open-World Dataset~\citep{jiang2025galaxea};
\emph{(ii) egocentric human manipulation}, contributed by EgoDex~\citep{hoque2026egodex};
\emph{(iii) high-fidelity simulation}, provided by InternData-A1~\citep{tian2026interndata} and RoboTwin~2.0~\citep{chen2026robotwin}; and
\emph{(iv) visuo-tactile manipulation datasets}, including RGB streams from the \emph{taccap-g1} subset of TacVerse~\citep{xense2026tacverse}, OpenNeoData~\citep{neoteai2026n0foundation}, Daimon-Infinity~\citep{daimon2026infinity}, and the FTP-1 data collection~\citep{yuan2026ftp1}.
In addition, the index incorporates trajectories from RBM-1M~\citep{liang2026robometer}, whose Open X-Embodiment subset~\citep{openx2024embodiment} provides DROID~\citep{khazatsky2024droid}, BridgeData V2~\citep{walke2023bridgedata}, Fractal from RT-1~\citep{brohan2023rt1}, BC-Z~\citep{jang2022bcz}, FurnitureBench~\citep{heo2023furniturebench}, and Language-Table~\citep{lynch2023languagetable}, alongside SOAR-Data~\citep{zhou2025soar}, LIBERO~\citep{liu2023libero}, ReWiND~\citep{zhang2025rewind} in Meta-World~\citep{yu2020metaworld}, and RH20T~\citep{fang2024rh20t}.

\paragraph{Optical tactile corpora.}
As shown in \cref{fig:data-sources}(b), TBE pretraining draws on 12 optical tactile sources covering DIGIT, DuraGel, GelSight Mini, and custom elastomer sensors: ToucHD-Force across DIGIT, DuraGel, and GelSight Mini alongside ToucHD-Mani~\citep{feng2026anytouch2}, TacQuad~\citep{feng2025anytouch}, the SSVTP~\citep{kerr2023ssvtp} subset of TVL~\citep{fu2024tvl}, YCB-Slide~\citep{suresh2023midastouch}, and Touch and Go~\citep{yang2022touchandgo}, together with tactile streams from TacVerse~\citep{xense2026tacverse}, the FreeTacMan~\citep{wu2026freetacman} subset of FTP-1~\citep{yuan2026ftp1}, the ARX-5 subset of OpenNeoData~\citep{neoteai2026n0foundation}, and the DM-DataClaw subset~\citep{zhu2026tacclawinfinity} of Daimon-Infinity~\citep{daimon2026infinity}. Optical tactile sensors render elastomer contact deformation as RGB or grayscale image frames, and TBE encodes reference-differenced tactile frames alongside frozen visual representations to isolate contact deformation from static sensor illumination.

\paragraph{Training and evaluation split isolation.}
All evaluation benchmarks are strictly separated from our training corpora. For TBE pretraining, we use only the official training splits of overlapping optical tactile datasets and exclude all evaluation splits from Touch and Go, TacBench, ToucHD, and UniVTAC. For TouchMeter progress training, we likewise retain only the training splits of shared manipulation datasets and exclude all evaluation splits from RBM-EVAL as well as all evaluation episodes used in LIBERO and UniVTAC policy benchmarks.

\subsection{Shared Interaction-Event Construction}
\label{sec:event-construction}

A core challenge in scaling contact-aware reward modeling is that optical tactile sensors directly reveal physical contact yet cover only a fraction of available manipulation trajectories, whereas gripper-aperture telemetry is widely logged across robot embodiments. To build consistent event supervision across heterogeneous hardware without requiring compatible physical units, we map both sensing modalities onto a shared set of discrete interaction timestamps $\mathcal{E}_{\mathrm{int}}$, whose corresponding frames serve as \emph{interaction keyframes}.

\paragraph{Optical tactile pathway.}
Whenever usable optical tactile streams are present, we detect contact transitions directly from consecutive frame-to-frame deformation changes. For each optical tactile sensor $s$, we compute the mean absolute difference between consecutive normalized frames in YUV color space:
\begin{equation}
  \Delta_t^{(s)} = \frac{1}{3}\sum_{c\in\{Y,U,V\}}
  \operatorname{mean}_{u}\left|
  \widetilde I_{t,c}^{(s)}(u) - \widetilde I_{t-1,c}^{(s)}(u)
  \right|,
  \label{eq:tactile-change}
\end{equation}
where $\widetilde I_{t,c}^{(s)}(u)$ denotes the normalized intensity of channel $c$ at pixel coordinate $u$. Sensor-specific thresholds calibrated on training data account for hardware-dependent noise floors and background drift. Hysteresis and a minimum temporal separation suppress chattering detections during sustained contact, after which candidates are temporally aligned and merged across sensors to produce $\mathcal{E}_{\mathrm{int}}$.

\paragraph{Gripper-aperture proxy pathway.}
When optical tactile frames are unavailable, gripper opening and closing provide scalable kinematic proxies for grasp acquisition and release. We standardize aperture direction across embodiments and normalize the measured gripper state $g_t$ using source-level closed and open calibration values:
\begin{equation}
  q_t = \operatorname{clip}\!\left(
  \frac{g_t - g_{\mathrm{closed}}}{g_{\mathrm{open}} - g_{\mathrm{closed}}},\,0,\,1
  \right),
  \label{eq:gripper-normalization}
\end{equation}
so that $q_t = 0$ represents a fully closed gripper and $q_t = 1$ a fully open gripper. Transitions between stable open and closed states are detected via hysteresis thresholds (illustrated in \cref{fig:data-bench}) and temporal confirmation, recorded at confirmation time, and merged across dual arms when present.

\paragraph{Separation of physical events from task semantics.}
Crucially, both pathways output timestamps of local physical or kinematic state changes without conflating them with task success. An empty gripper closure or a premature object drop still produces a valid timestamp in $\mathcal{E}_{\mathrm{int}}$. Delegating semantic interpretation to the instruction-conditioned backbone allows TouchMeter to learn \emph{when} interactions happen from sensor cues while determining \emph{whether} each interaction advances the instructed task from visual history and outcome supervision.

\subsection{Structured Video-Analysis Annotations}
\label{sec:video-annotations}

Scalar temporal targets alone cannot teach a reward model why an execution succeeds or fails, such as distinguishing a well-executed grasp on the wrong object from genuine progress toward the instructed goal. We therefore annotate the trajectory corpus using Qwen3.7-Flash~\citep{qwen37} with five structured fields:
\emph{[Core Task]} summarizes the overall manipulation activity;
\emph{[Plot Summary]} lists the ordered sub-steps executed in the clip; and
\emph{[Camera and Core Constraints]} documents viewpoint geometry and task-relevant physical constraints.
Following RynnValue~\citep{huang2026rynnvalue}, we also annotate two orthogonal binary assessments: \emph{[Match]}, indicating whether the observed execution attempts the specified instruction, and \emph{[Success]}, indicating whether that task is actually completed. Separating these two fields ensures that an unsuccessful attempt at the right task is distinguished from a mismatched instruction.

\section{TouchMeter Architecture and Training}
\label{sec:method}

\paragraph{Problem formulation and overview.}
Given a natural-language task instruction $\ell$ and a causal observation history $\mathcal{H}_t = \{o_1, \dots, o_t\}$, where each observation $o_\tau$ provides visual frames $V_\tau$ along with optional optical tactile images $T_\tau$ and gripper states $G_\tau$, TouchMeter estimates three coupled per-step quantities: normalized task progress $p_t \in [0, 1]$, current interaction-event probability $k_t \in [0, 1]$, and remaining time in seconds until the next interaction event $d_t \geq 0$. Throughout this report, uppercase P, K, and D denote the learned query tokens and their prediction heads, lowercase $p_t, k_t, d_t$ denote their scalar predictions, and a superscript $*$ marks ground-truth supervision targets.

\begin{figure}[htbp]
\centering
\includegraphics[width=\linewidth]{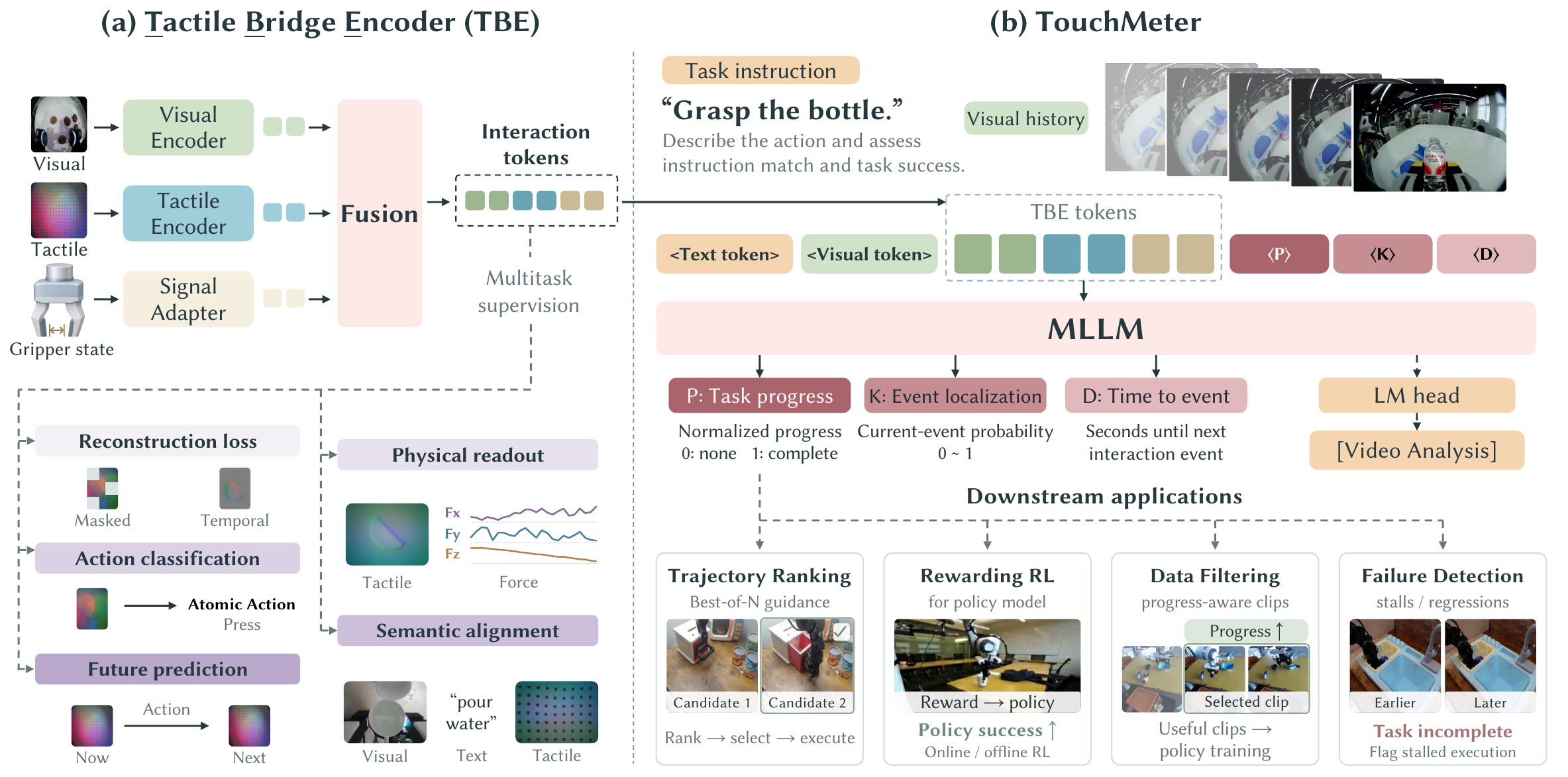}
\caption{\textbf{TouchMeter architecture: multimodal interaction encoding coupled with event-aware reward prediction.}
(a) The Tactile Bridge Encoder (TBE) fuses available {\setlength{\fboxsep}{1pt}\colorbox[HTML]{D0E2C8}{visual}}, {\setlength{\fboxsep}{1pt}\colorbox[HTML]{9FCDDA}{tactile}}, and {\setlength{\fboxsep}{1pt}\colorbox[HTML]{F4EFDF}{gripper-state}} streams into compact interaction tokens under five multitask objectives (masked reconstruction, physical readout, action classification, semantic alignment, and future prediction).
(b) TouchMeter feeds the task instruction, visual observation history, and projected frozen TBE tokens into a causal Qwen3.5-4B backbone (shown schematically for one step; in practice, TBE tokens and query tokens are interleaved after each of the eight visual frames). Matching colors link the {\setlength{\fboxsep}{1pt}\colorbox[HTML]{A9656B}{\textcolor{white}{P}}}, {\setlength{\fboxsep}{1pt}\colorbox[HTML]{C68E92}{K}}, and {\setlength{\fboxsep}{1pt}\colorbox[HTML]{E1B8BB}{D}} causal queries to their prediction heads: P estimates normalized task progress $p_t\in[0,1]$ (0: no progress; 1: task complete), K predicts current interaction-event probability $k_t\in[0,1]$, and D forecasts remaining seconds $d_t\geq0$ until the next interaction event. An auxiliary LM head generates structured video analysis during training, while scalar P outputs support trajectory ranking, policy reward shaping, clip filtering, and failure detection at inference.}
\label{fig:framework}
\label{fig:omni}
\label{fig:method}
\end{figure}

As illustrated in \cref{fig:framework}, TouchMeter follows a two-stage design that decouples low-level physical interaction encoding from instruction-conditioned temporal reasoning. First, we pretrain the Tactile Bridge Encoder (TBE; \cref{sec:omni}) across heterogeneous visual, tactile, and gripper-state subsets to produce modality-flexible local interaction tokens. Second, we freeze TBE and inject its tokens into a causal Qwen3.5-4B backbone trained jointly with P, K, D, and structured language objectives (\cref{sec:progress-model}). Finally, \cref{sec:setup} details the full training recipe, event-aware sampling, temporal augmentations, and hyperparameters.

\subsection{Tactile Bridge Encoder (TBE)}
\label{sec:omni}

\paragraph{Motivation.}
External RGB cameras frequently miss subtle elastomer deformation, incipient slip, and contact force buildup, whereas tactile-only encoders cannot operate on RGB-only benchmarks or embodiments lacking tactile sensors. To bridge both deployment regimes, TBE maps whatever subset of visual ($V$), optical tactile ($T$), and gripper-state ($G$) inputs is available into a shared space of local interaction tokens (\cref{fig:framework}(a)).

\paragraph{Architecture and modality-subset fusion.}
Separate ViT-B/16 backbones encode visual frames and four-frame reference-differenced optical tactile clips with tubelet length 2, followed by spatial pooling and projection into 768-dimensional tokens, while a lightweight MLP signal adapter encodes gripper-state measurements. A lightweight transformer~\citep{vaswani2017attention} fuses only the valid tokens present in each example, outputting compact interaction tokens without requiring zero-padded dummy inputs for missing sensors. During pretraining, we freeze the visual backbone while updating the tactile backbone, multimodal adapters, fusion transformer, and shared readout. Each training example is exposed under both its full available modality set and feasible subsets with 25\% gripper-state dropout, ensuring the fusion transformer exploits complementary visuo-tactile evidence when present while remaining well-calibrated under reduced-modality or visual-only inputs.

\paragraph{Multitask physical pretraining.}
Following AnyTouch~2~\citep{feng2026anytouch2} and masked autoencoding~\citep{he2022mae}, TBE is trained with five complementary objectives computed strictly over valid supervision targets. Masked reconstruction $\mathcal{L}_{\mathrm{rec}}$ applies 75\% spatial tube masking to recover tactile observations, temporal tactile differences, and gripper states; physical readout $\mathcal{L}_{\mathrm{phys}}$ supervises three-axis contact force and physical contact properties; action classification $\mathcal{L}_{\mathrm{act}}$ classifies atomic contact actions; semantic alignment $\mathcal{L}_{\mathrm{sem}}$ contrasts fused interaction tokens against frozen 512-dimensional image and text embeddings using a contrastive bank of size 64; and future prediction $\mathcal{L}_{\mathrm{future}}$ predicts action-conditioned future tactile latents and gripper-opening changes. The total TBE pretraining loss is:
\begin{equation}
  \mathcal{L}_{\mathrm{TBE}} = \mathcal{L}_{\mathrm{rec}} + \mathcal{L}_{\mathrm{phys}}
  + 0.1\mathcal{L}_{\mathrm{act}} + 0.1\mathcal{L}_{\mathrm{sem}} + 0.1\mathcal{L}_{\mathrm{future}}.
  \label{eq:omni-loss}
\end{equation}

\paragraph{Why TBE helps even under RGB-only inference.}
A key design property of TBE is that its visual pathway remains active and informative even when tactile and gripper inputs are absent downstream. Through modality-subset pretraining over masked tactile reconstruction, force readout, atomic action classification, semantic alignment, and future prediction, TBE learns dense spatio-temporal representations that complement the MLLM's native image encoder and capture interaction dynamics beyond static appearance. Even when tactile and gripper inputs are unavailable, visual observations therefore pass through TBE's dense spatio-temporal interaction space rather than acting as redundant visual capacity. Our controlled ablations in \cref{sec:ablations} verify both sides of this bridge: TBE improves cross-embodiment RGB-only trajectory ranking and directional grounding while unlocking strong tactile responsiveness when optical touch is present.

\subsection{Event-Aware Task Progress Estimation}
\label{sec:progress-model}
\label{sec:labels}

\paragraph{Causal multimodal architecture.}
TouchMeter pairs local physical interaction evidence from frozen TBE tokens with long-horizon instruction-conditioned reasoning in a Qwen3.5-4B~\citep{qwen2026qwen35} backbone (\cref{fig:framework}(b)). Given a task instruction $\ell$ and a sequence of eight visual observations, we project all valid frozen TBE tokens at each step into the backbone's embedding space and insert them immediately after that step's native visual tokens. Three learned query tokens, $\langle\mathrm{P}\rangle$, $\langle\mathrm{K}\rangle$, and $\langle\mathrm{D}\rangle$, are placed immediately after each observation's multimodal tokens and attend strictly causally to the task instruction and past-to-current history. Three parallel prediction heads decode $p_t$, $k_t$, and $d_t$ from their respective hidden states. Because TBE handles arbitrary valid subsets of $(V, T, G)$, the exact same TouchMeter weights operate seamlessly across RGB-only and visuo-tactile deployments. At inference, reading $p_t$ at the final observed frame directly yields the progress estimate in a single causal forward pass without future frames or autoregressive text generation.

\paragraph{Task-progress estimation (P).}
To preserve the distinction between reaching the end of a sampled observation window and completing the instructed task, all progress targets are assigned on the full source timeline \emph{before} sequence sampling; any sampled prefix or sub-segment inherits its original source-timeline targets rather than being rescaled to end at $1$. For an instructed trajectory of length $N$ that is not marked failed or suboptimal, intermediate frame $i$ at timestamp $t_i$ receives a weak ordering target $p_{t_i}^* = i/(N-1)$ with low weight $0.1$. Verified endpoints receive full weight $1.0$: recorded successes receive $p^* = 1$, available partial-success scores are used directly, and unknown outcomes are masked. Importantly, trajectories marked failed or suboptimal are excluded from intermediate linear-ramp targets, preventing the model from learning to ramp progress upward blindly during unsuccessful rollouts. The P head applies two-hot cross-entropy supervision over 256 uniformly spaced bins spanning $[0, 1]$ and outputs the expected bin value $p_t$.

\paragraph{Interaction-event localization (K) and time-to-event countdown (D).}
The K and D heads explicitly ground the backbone's temporal representations in the physical interaction keyframes $\mathcal{E}_{\mathrm{int}}$ constructed in \cref{sec:event-construction}.
The \textbf{K head} localizes discrete interaction transitions: its binary target $k_t^*$ equals $1$ at each interaction keyframe and the immediately following frame, providing one-frame temporal tolerance against sub-frame contact ambiguity, and equals $0$ at covered non-event frames, while uncovered intervals are masked. K outputs $k_t \in [0, 1]$ via a sigmoid activation trained with binary cross-entropy loss $\mathcal{L}_K$.
Because discrete keyframes are temporally sparse, the \textbf{D head} provides dense, continuous temporal shaping across every frame between interactions by forecasting the time in seconds until the first strictly later interaction event:
\begin{equation}
  d_t^* = \min_{\tau \in \mathcal{E}_{\mathrm{int}}:\,\tau > t} (\tau - t).
  \label{eq:event-distance}
\end{equation}
The strict inequality $\tau > t$ selects the \emph{subsequent} event even when $t$ itself is a keyframe. Consequently, a keyframe can carry positive K and positive D supervision simultaneously: K flags the ongoing contact transition while D resets sharply upward to count down toward the next transition, inducing a clean sawtooth signal across task phases. We regress $\log(1 + d_t^*)$ with Smooth L1 loss $\mathcal{L}_D$ to balance short- and long-horizon errors, inverting the transform via $\exp(\cdot) - 1$ at inference. Because countdown targets require calibrated physical time and continuous coverage through the next event, right-censored frames at or after a trajectory's final recorded event and clips with resampled or uncalibrated video clocks are masked. Trajectories lacking a tactile or gripper event source contribute zero K and D loss.

\paragraph{Joint structured language supervision.}
To ensure that predicted progress reflects goal-relevant semantic achievement rather than ungrounded arm motion, we jointly supervise the backbone's language modeling head using the structured video annotations from \cref{sec:video-annotations}. Every fourth training batch samples eight chronological observations from complete trajectories and appends the target structured video analysis, covering \emph{[Core Task]}, \emph{[Plot Summary]}, \emph{[Camera and Core Constraints]}, \emph{[Match]}, and \emph{[Success]}, strictly \emph{after} all observation and query tokens. This token placement enforces strict causality so P, K, and D predictions never attend to future answer text. Let $\mathcal{L}_{\mathrm{lang}}$ denote the token-averaged cross-entropy over valid answer tokens, which is active on joint language batches and zero on P/K/D-only batches. The total TouchMeter training objective is:
\begin{equation}
  \mathcal{L}_{\mathrm{task}} = \mathcal{L}_P + \mathcal{L}_K + \mathcal{L}_D + 2\mathcal{L}_{\mathrm{lang}},
  \label{eq:task-loss}
\end{equation}
where each component averages over its valid unmasked labels.

\subsection{Training Protocol, Event-Aware Sampling, and Implementation Details}
\label{sec:setup}

\Cref{tab:tbe-hyperparameters} consolidates the complete optimization and architectural settings for both TBE pretraining and TouchMeter progress training. Below we detail the data sampling, temporal augmentation, and negative-instruction strategies that stabilize training across heterogeneous sources.

\begin{table}[htbp]
\centering
\caption{\textbf{Training specifications for TBE pretraining and TouchMeter progress training.}}
\label{tab:tbe-hyperparameters}
\footnotesize
\renewcommand{\arraystretch}{1.15}
\begin{tabular}{@{}%
  >{\raggedright\arraybackslash}p{\dimexpr0.19\linewidth-4.56pt\relax}@{\hspace{6pt}}%
  >{\raggedright\arraybackslash}p{\dimexpr0.285\linewidth-6.84pt\relax}@{\hspace{12pt}}%
  >{\raggedright\arraybackslash}p{\dimexpr0.22\linewidth-5.28pt\relax}@{\hspace{6pt}}%
  >{\raggedright\arraybackslash}p{\dimexpr0.305\linewidth-7.32pt\relax}@{}}
\toprule
\multicolumn{2}{@{}l}{\textbf{(a) TBE Pretraining}} & \multicolumn{2}{@{}l@{}}{\textbf{(b) TouchMeter Progress Training}} \\
\cmidrule(r{12pt}){1-2}\cmidrule(l{0pt}){3-4}
\textbf{Hyperparameter} & \textbf{Setting} & \textbf{Hyperparameter} & \textbf{Setting} \\
\midrule
Training corpus & 5.3M multimodal windows (V, T, G) & Training corpus & 3.84M records (1.50M event-indexed) \\
Visual backbone & ViT-B/16 (frozen) & Multimodal backbone & Qwen3.5-4B (trainable) \\
Tactile backbone & ViT-B/16 (trainable) & TBE encoder state & Frozen \\
Tactile clip length & 4 frames & Sequence length & 8 obs.\ (event-aware snapping) \\
Tubelet length & 2 & P head bins & 256 uniform bins on $[0, 1]$ \\
Token dimension & 768 & P/K/D cohort mix & 40\% tactile, 30\% Robometer, 30\% other \\
Semantic dim. & 512 & Temporal orderings & Fwd 0.5, rewind 0.3, rev.\ 0.1, shuf.\ 0.1 \\
Spatial tube masking & 75\% & Wrong-instruction prob. & 20\% ($p^*{=}0$, wt.\ 1.0; K/D kept) \\
Gripper dropout & 25\% & Intermediate P weight & 0.1 \\
Contrastive bank & 64 & Endpoint P weight & 1.0 \\
Training epochs & 40 & Final frame P weight & $2\times$ \\
Batch size & 512 & Batch size & 128 \\
Optimizer & AdamW ($\beta_1{=}0.9,\ \beta_2{=}0.99$) & Optimizer & AdamW ($\beta_1{=}0.9,\ \beta_2{=}0.95$) \\
Weight decay & 0.1 & Joint language freq. & Every 4th batch \\
Learning rate & $2{\times}10^{-5}$ (tac.), $10^{-4}$ (rest) & Learning rate & $10^{-6}$ \\
LR schedule & 1-epoch warmup, linear decay & LR schedule & 100-step warmup, constant \\
Gradient clip & Global norm $\leq 5.0$ & Joint language mix & 80\% matched-task, 20\% pooled S/F \\
Loss weights (Eq.~\ref{eq:omni-loss}) & $\mathcal{L}_{\mathrm{rec}}{:}1,\ \mathcal{L}_{\mathrm{phys}}{:}1,\ \mathcal{L}_{\mathrm{act}}{:}0.1,$ $\mathcal{L}_{\mathrm{sem}}{:}0.1,\ \mathcal{L}_{\mathrm{future}}{:}0.1$ & Loss weights (Eq.~\ref{eq:task-loss}) & $\mathcal{L}_P{:}1,\ \mathcal{L}_K{:}1,\ \mathcal{L}_D{:}1,\ \mathcal{L}_{\mathrm{lang}}{:}2$ \\
\bottomrule
\end{tabular}
\end{table}

\paragraph{TBE pretraining.}
TBE is pretrained for 40 epochs over 5.3M multimodal windows using AdamW~\citep{loshchilov2019adamw} with batch size 512, weight decay 0.1, $(\beta_1, \beta_2) = (0.9, 0.99)$, 1 epoch of linear warmup followed by linear decay, and global gradient-norm clipping at 5.0. Both visual and tactile branches initialize from the same ViT-B/16 checkpoint; the visual backbone remains frozen while the tactile backbone trains at learning rate $2\times 10^{-5}$ and all adapters, fusion transformer layers, and task readouts train at $10^{-4}$.

\paragraph{TouchMeter optimization and event-aware frame sampling.}
With TBE kept frozen, TouchMeter trains the Qwen3.5-4B backbone and P, K, and D heads on the 3.84M-record progress index using AdamW with batch size 128, $(\beta_1, \beta_2) = (0.9, 0.95)$, 100 warmup steps, and a constant learning rate of $10^{-6}$. Each sequence samples eight observations from a randomly selected trajectory segment. Uniform subsampling over long clips frequently skips brief contact transitions; therefore, we apply \emph{event-aware snapping}, aligning each initially sampled frame index to the nearest interaction keyframe candidate within its local temporal interval and retaining the original frame when no candidate exists. This strategy preserves the eight-frame compute budget, exact segment endpoints, and chronological presentation order while keeping all P, K, and D labels anchored to the true source timeline.

\paragraph{Cohort mixing, temporal augmentations, and wrong-instruction negatives.}
On P/K/D-only batches, trajectories are sampled with a 40\% / 30\% / 30\% mixture across the optical tactile cohort, Robometer cohort, and remaining manipulation cohort, ensuring rich visuo-tactile representation without under-representing general RGB benchmarks. To prevent monotonic time-index shortcuts and sharpen regression detection, we apply four temporal presentation orderings: forward with probability 0.5, rewind with probability 0.3, reverse with probability 0.1, and shuffled with probability 0.1. Progress targets always follow their displayed source frames, whereas K and D labels are masked whenever non-chronological reordering invalidates physical event timing. To enforce strict instruction sensitivity, we substitute mismatched instructions with probability 20\%; wrong-instruction sequences receive zero progress targets at base weight 1.0 while \emph{retaining} valid sensor-derived K and D targets, reflecting the physical fact that changing the language prompt alters task advancement without changing physical contact in the video. Across every sequence, the progress-loss weight on the final displayed observation is doubled before computing the weighted mean, sharpening endpoint accuracy for terminal reward evaluation. Finally, every fourth batch applies joint language supervision on balanced successful and failed executions, drawing 80\% of success--failure pairs from matching data sources and tasks and 20\% from the full success and failure pools.

\section{Benchmark Evaluations and Policy Improvement}
\label{sec:benchmarks}
\label{sec:experiments}

This section evaluates TouchMeter and its Tactile Bridge Encoder against publicly released tactile encoders and 4B and 8B vision-language reward models under unified evaluation protocols. We cover frozen tactile representation transfer in \cref{sec:tbe-eval}, temporal progress estimation and out-of-distribution trajectory ranking on RBM-EVAL in \cref{sec:progress-eval}, instruction grounding via language--video matching in \cref{sec:lang-video-match}, and downstream offline and online policy steering on LIBERO and UniVTAC in \cref{sec:offline-policy}. Controlled within-architecture ablations, tactile conditioning tests, event-head diagnostics, and qualitative trajectory analyses are presented in \cref{sec:ablations-chapter}.

\subsection{Interaction Representation Evaluation}
\label{sec:tbe-eval}

We first verify whether TBE learns strong, transferable physical interaction features prior to integration with TouchMeter, evaluating frozen TBE representations across five optical tactile perception benchmarks and closed-loop visuo-tactile manipulation policy transfer.

\begin{table}[htbp]
\centering
\caption{\textbf{Frozen-encoder transfer across tactile perception and manipulation benchmarks.}
Object/TAG~\citep{yang2022touchandgo} evaluates material recognition; Sparsh (TacBench; \citealp{higuera2024sparsh}; Mini: GelSight Mini) and ToucHD~\citep{feng2026anytouch2} evaluate slip detection and force estimation; UniVTAC~\citep{chen2026univtac} reports mean closed-loop policy success over 17 evaluation seeds per task. Acc., F1, and Succ.\ are in \%; force errors sum three per-axis RMSEs (mN). Bold denotes the best result per column; N/A indicates that the method cannot be evaluated under the corresponding protocol.}
\label{tab:encoder}
\small
\setlength{\tabcolsep}{4.5pt}
\renewcommand{\arraystretch}{1.15}
\begin{tabular}{lcccccc}
\toprule
& \textbf{Object} & \multicolumn{3}{c}{\textbf{Sparsh (TacBench)}} & \textbf{ToucHD} & \textbf{UniVTAC} \\
\cmidrule(lr){2-2}\cmidrule(lr){3-5}\cmidrule(lr){6-6}\cmidrule(lr){7-7}
\textbf{Encoder} &
\shortstack{\strut TAG\\Acc. $\uparrow$} &
\shortstack{\strut DIGIT\\Slip F1 $\uparrow$} &
\shortstack{\strut DIGIT\\$\Delta$Force $\downarrow$} &
\shortstack{\strut Mini\\Force $\downarrow$} &
\shortstack{\strut DIGIT\\Force $\downarrow$} &
\shortstack{\strut Mean\\Succ. $\uparrow$} \\
\midrule
AnyTouch~2~\citep{feng2026anytouch2} & 75.63 & 80.84 & 100.89 & 209.33 & 1028.07 & 50.00 \\
UniVTAC~\citep{chen2026univtac} & 30.18 & 40.52 & 153.26 & 1729.69 & 4912.31 & 58.82 \\
FTP-1~\citep{yuan2026ftp1} & N/A & N/A & N/A & N/A & N/A & 35.29 \\
T3~\citep{zhao2025t3} & 43.81 & 38.45 & 163.26 & 558.37 & 4978.04 & 32.35 \\
Sparsh-MAE~\citep{higuera2024sparsh} & 57.77 & 77.90 & 112.01 & 309.58 & 2795.78 & 50.00 \\
\addlinespace[2pt]
\rowcolor{caTableBlue}
\textbf{TBE (Ours)} & \textbf{82.55} & \textbf{85.12} & \textbf{82.54} & \textbf{197.87} & \textbf{951.66} & \textbf{61.76} \\
\bottomrule
\end{tabular}
\end{table}

\paragraph{Frozen-encoder tactile perception.}
We train linear or lightweight task heads from scratch on Touch and Go material recognition~\citep{yang2022touchandgo}, TacBench~\citep{higuera2024sparsh} covering DIGIT slip detection, DIGIT $\Delta$Force, and GelSight Mini Force, and ToucHD~\citep{feng2026anytouch2} DIGIT Force. We compare against official pretrained weights of AnyTouch~2~\citep{feng2026anytouch2}, UniVTAC~\citep{chen2026univtac}, T3~\citep{zhao2025t3}, and Sparsh-MAE~\citep{higuera2024sparsh}, keeping every tactile encoder strictly frozen. FTP-1~\citep{yuan2026ftp1} is marked as N/A on these five perception benchmarks because it trains separate sensor-specific encoders and does not release pretrained encoders matching the optical tactile sensors used in these evaluation datasets. All perception probes use optical tactile frames alone without visual or gripper-state inputs, sharing train and test splits, augmentations, losses, and final-epoch evaluation while preserving each baseline's native preprocessing and feature dimensions. Object and ToucHD heads train with AdamW at learning rate $2\times 10^{-4}$ and batch size 64 for 50 epochs, whereas TacBench heads train with Adam~\citep{kingma2015adam} at learning rate $10^{-4}$ and batch size 100 for 51 epochs. As shown in \cref{tab:encoder}, frozen TBE features lead all five perception metrics, improving TAG accuracy by 6.92 percentage points to 82.55\% versus 75.63\% and DIGIT slip F1 by 4.28 percentage points to 85.12\% versus 80.84\% over AnyTouch~2, while reducing three-axis force RMSE across all three force estimation benchmarks.

\paragraph{Closed-loop policy transfer on UniVTAC.}
To test whether these representation gains transfer to closed-loop contact-rich control, we evaluate every encoder, including FTP-1~\citep{yuan2026ftp1}, as a frozen tactile feature extractor inside a shared ACT policy~\citep{zhao2023act} on UniVTAC~\citep{chen2026univtac}, paired with a trainable tactile pooling module and visual branch. Each policy trains on 40 demonstrations with 10 validation trajectories per task using shared head-camera and joint-state observations for 4,000 updates with 50-step action chunks; checkpoints are validated every 500 updates, and the lowest-validation-loss checkpoint is evaluated in closed loop over 17 seeds per task. Frozen TBE achieves the highest mean closed-loop success rate at 61.76\% (\cref{tab:encoder}), surpassing both general-purpose tactile encoders at 50.00\% and UniVTAC's own in-domain encoder at 58.82\%.

\subsection{Task Progress Estimation and Trajectory Ranking}
\label{sec:progress-eval}

\begin{table}[htbp]
\centering
\caption{\textbf{Progress estimation and trajectory ranking on RBM-EVAL}~\citep{liang2026robometer} (RGB-only inference). All models are re-evaluated using their publicly released official weights under a unified protocol. VOC follows the original five-prefix, eight-frame protocol~\citep{liang2026robometer}; VOC-last evaluates predictions strictly at each prefix endpoint. Bold denotes the best result per column; N/A indicates that the method cannot be evaluated under the corresponding protocol.}
\label{tab:rbm}
\small
\setlength{\tabcolsep}{5pt}
\renewcommand{\arraystretch}{1.15}
\begin{tabular}{w{l}{5.8cm}w{c}{1.55cm}w{c}{1.70cm}w{c}{1.55cm}w{c}{1.70cm}w{c}{1.95cm}}
\toprule
& \multicolumn{2}{c}{\textbf{ID} $\uparrow$} & \multicolumn{3}{c}{\textbf{OOD} $\uparrow$} \\
\cmidrule(lr){2-3}\cmidrule(lr){4-6}
\textbf{Model} & \textbf{VOC} & \textbf{VOC-last} & \textbf{VOC} & \textbf{VOC-last} & \textbf{Kendall $\tau_a$} \\
\midrule
VLAC-8B~\citep{zhai2025VLAC} & 0.58 & 0.62 & 0.71 & 0.77 & 0.03 \\
TOPReward~\citep{chen2026topreward} & 0.49 & 0.47 & 0.52 & 0.46 & 0.25 \\
Robo-Dopamine-8B~\citep{tan2025robodopamine} & 0.75 & 0.82 & 0.73 & 0.84 & 0.41 \\
RoboReward-4B~\citep{lee2026roboreward} & 0.85 & 0.85 & 0.89 & 0.89 & 0.50 \\
RoboReward-8B~\citep{lee2026roboreward} & 0.86 & 0.86 & 0.91 & 0.91 & 0.50 \\
Robometer-4B~\citep{liang2026robometer} & 0.84 & 0.79 & 0.93 & 0.88 & 0.65 \\
RynnValue-4B~\citep{huang2026rynnvalue} & N/A & N/A & N/A & N/A & 0.67 \\
RynnValue-8B~\citep{huang2026rynnvalue} & N/A & N/A & N/A & N/A & 0.70 \\
\rowcolor{caTableBlue}
\textbf{TouchMeter (Ours)} & \textbf{0.95} & \textbf{0.93} & \textbf{0.93} & \textbf{0.95} & \textbf{0.74} \\
\bottomrule
\end{tabular}
\end{table}

\paragraph{Baselines and unified evaluation protocol.}
We evaluate full TouchMeter on RBM-EVAL~\citep{liang2026robometer} against publicly released official weights of seven vision-language reward and value models spanning 4B and 8B parameter scales: VLAC-8B~\citep{zhai2025VLAC}, TOPReward~\citep{chen2026topreward}, Robo-Dopamine-8B~\citep{tan2025robodopamine}, RoboReward 4B and 8B~\citep{lee2026roboreward}, Robometer-4B~\citep{liang2026robometer}, and RynnValue 4B and 8B~\citep{huang2026rynnvalue}. Because RBM-EVAL supplies only RGB frames and language instructions without tactile or gripper streams, TouchMeter operates purely in RGB-only mode using TBE's visual pathway. All models are re-evaluated under a unified protocol reporting in-distribution and out-of-distribution Value-Order Correlation, denoted VOC, along with VOC-last and OOD Kendall's $\tau_a$, where ID and OOD denote the in-distribution and out-of-distribution splits. Specifically, VOC computes the Spearman rank correlation between predicted task progress and ground-truth temporal order across frames of successful trajectories. Following the official RynnValue evaluation protocol, VOC and VOC-last are marked as N/A for RynnValue because it predicts unnormalized remaining time rather than normalized task progress and does not evaluate VOC in its original paper.

\paragraph{Diagnosing the VOC prefix-slot shortcut.}
In the original five-prefix, eight-frame VOC protocol~\citep{liang2026robometer}, trajectories are truncated into five prefixes and eight frames indexed by $j \in \{0,\dots,7\}$ are uniformly sampled per prefix. Pooling predictions across all eight frame slots inadvertently binds slot index $j$ to an approximately quadratic normalized-time target distribution across prefixes: a completely blind, image-independent rule $\tilde p_j = (j/7)^2$ achieves \textbf{over 0.99 VOC} on both fixed ID and OOD splits despite ignoring every observation. To eliminate this shortcut, we evaluate \textbf{VOC-last}, which reads strictly the terminal prediction $p_7$ at each prefix endpoint and computes its Spearman rank correlation with the true normalized endpoint time across the five cutoffs, averaged equally across sources. Under VOC-last, any image-independent slot function outputs a constant $\tilde p_7 = 1$ and scores \textbf{0.00} under the evaluator's convention. We further note that correlation metrics are invariant to positive affine rescaling and measure monotonic ordering within successful trajectories, whereas OOD Kendall's $\tau_a$ tests whether terminal scores separate trajectories of differing quality; reporting both evaluates complementary aspects of progress modeling.

\paragraph{Main RBM-EVAL results.}
As reported in \cref{tab:rbm}, TouchMeter achieves the highest scores across every metric despite using a 4B backbone. On the shortcut-free VOC-last metric, TouchMeter reaches \textbf{0.93} on ID and \textbf{0.95} on OOD, outperforming the strongest baseline RoboReward-8B by +0.07 on ID and +0.04 on OOD and surpassing Robometer-4B by +0.14 on ID and +0.07 on OOD, whereas Robometer-4B drops noticeably from 0.84 to 0.79 on ID and from 0.93 to 0.88 on OOD when moving from VOC to VOC-last. On OOD trajectory quality ranking, TouchMeter reaches a Kendall's $\tau_a$ of \textbf{0.74}, outperforming RynnValue-8B at 0.70, RynnValue-4B at 0.67, Robometer-4B at 0.65, and RoboReward-8B at 0.50.

\subsection{Instruction Grounding via Language\textendash Video Matching}
\label{sec:lang-video-match}

Strong temporal correlation on matched videos does not by itself verify that a reward model conditions its score on the task instruction rather than generic arm motion. We therefore directly evaluate instruction sensitivity via cross-task language--video matching.

\paragraph{Protocol and native scoring.}
We pair 233 successful RBM-1M-OOD trajectories~\citep{liang2026robometer} across six sources with 41 distinct instructions, treating each trajectory's reference instruction as positive and the remaining 40 as negatives without manual adjudication of near-paraphrases. Every model receives eight uniformly sampled chronological RGB frames, with final-frame padding for short clips, and retains its intended native readout under shared pairing and metric code: VLAC-8B accumulates adjacent-frame progress; Robo-Dopamine-8B compares initial and final frames against a gray goal image; TOPReward min--max normalizes prefix token log-probabilities; RoboReward-4B normalizes generated terminal ratings; Robometer-4B reads terminal progress; RynnValue-4B gates remaining-time progress by its predicted instruction match; and TouchMeter passes visual frames through the backbone and TBE's visual branch and directly reads the terminal 256-bin progress expectation without text generation or Match gating.

\begin{figure}[htbp]
\centering
\begin{minipage}[b]{0.137\textwidth}
\centering
\makebox[\linewidth][c]{\fontsize{6.8}{8}\selectfont VLAC-8B}\par
\vspace{3pt}
\includegraphics[width=\linewidth]{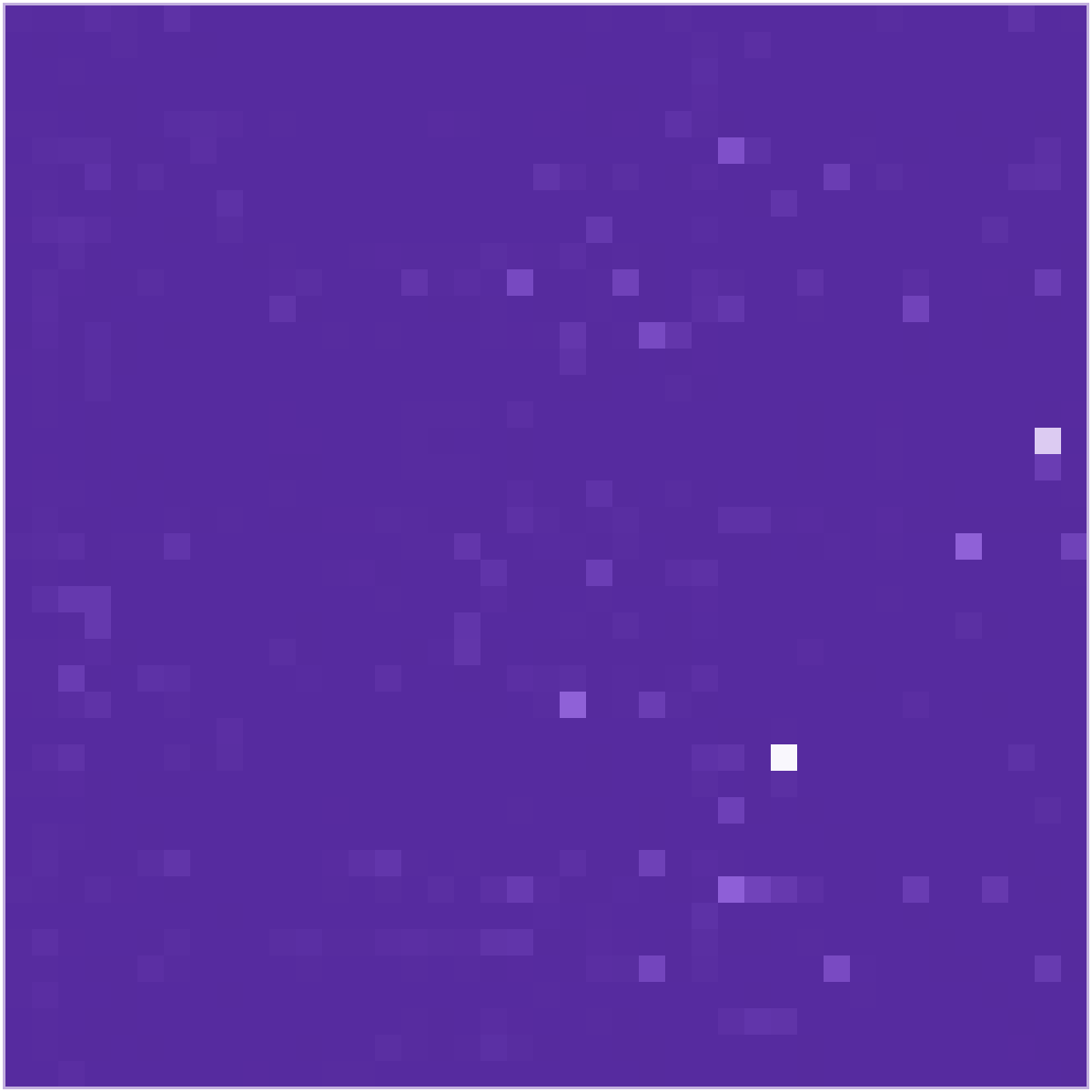}
\end{minipage}\hfill%
\begin{minipage}[b]{0.137\textwidth}
\centering
\makebox[\linewidth][c]{\fontsize{6.8}{8}\selectfont Robo-Dopamine-8B}\par
\vspace{3pt}
\includegraphics[width=\linewidth]{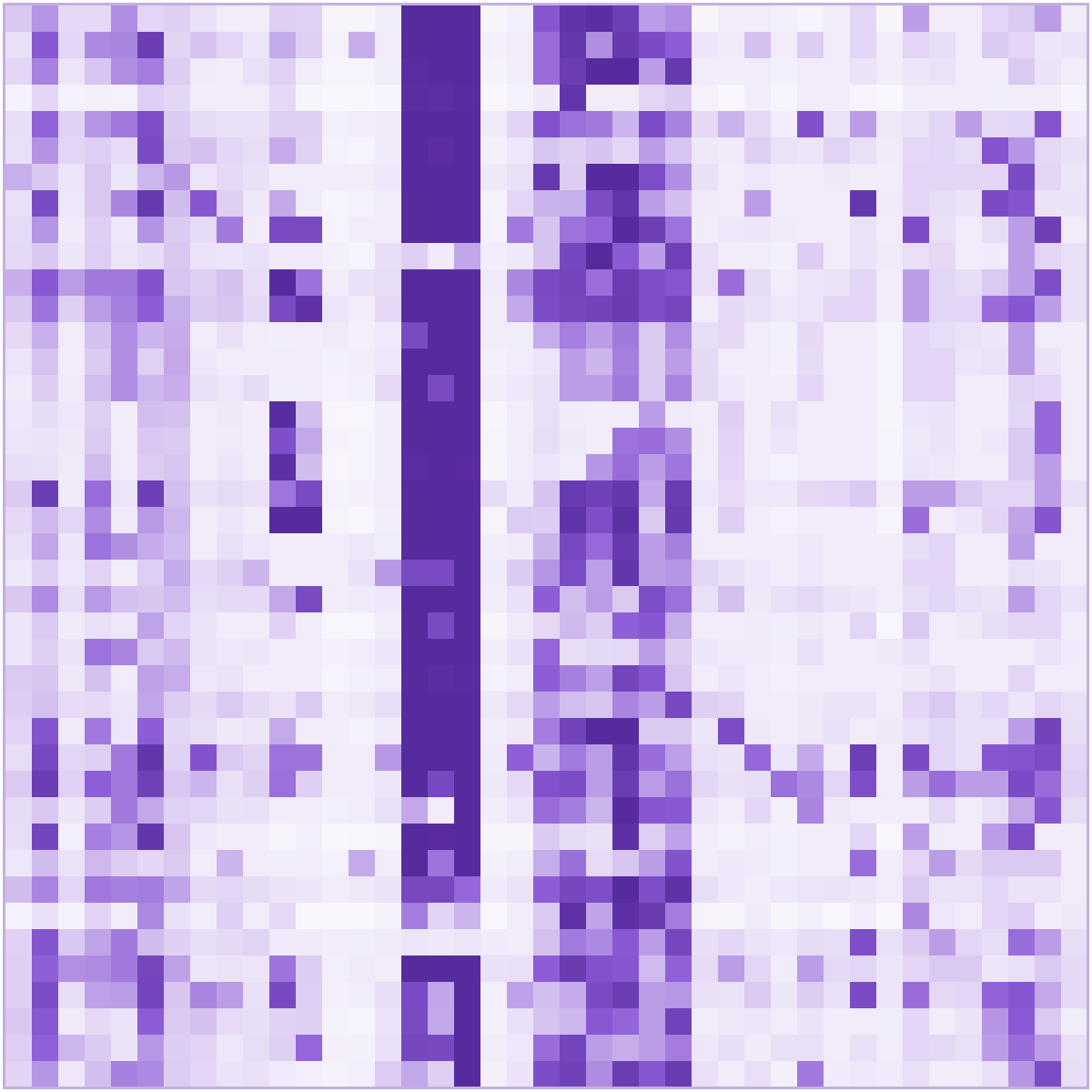}
\end{minipage}\hfill%
\begin{minipage}[b]{0.137\textwidth}
\centering
\makebox[\linewidth][c]{\fontsize{6.8}{8}\selectfont TOPReward}\par
\vspace{3pt}
\includegraphics[width=\linewidth]{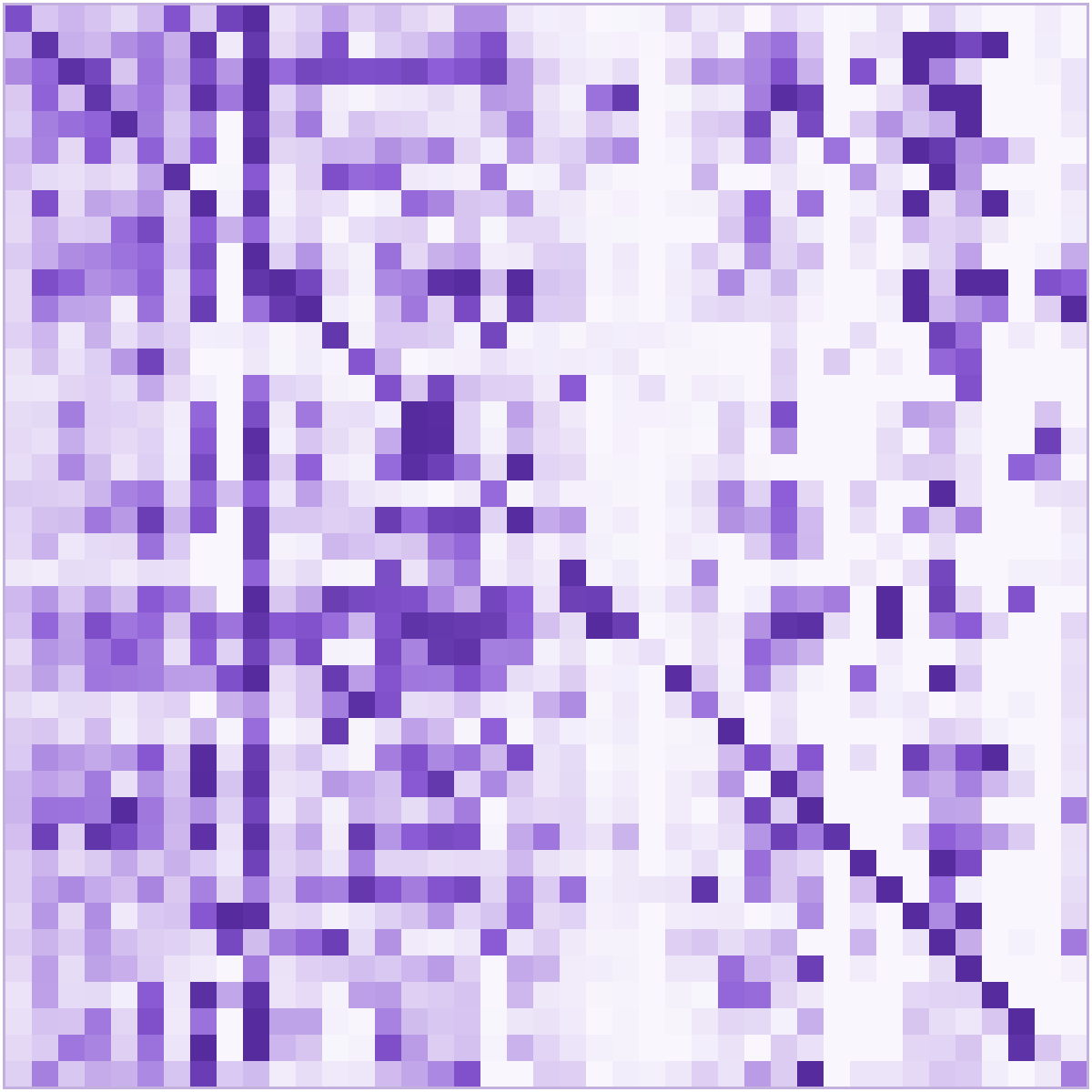}
\end{minipage}\hfill%
\begin{minipage}[b]{0.137\textwidth}
\centering
\makebox[\linewidth][c]{\fontsize{6.8}{8}\selectfont RoboReward-4B}\par
\vspace{3pt}
\includegraphics[width=\linewidth]{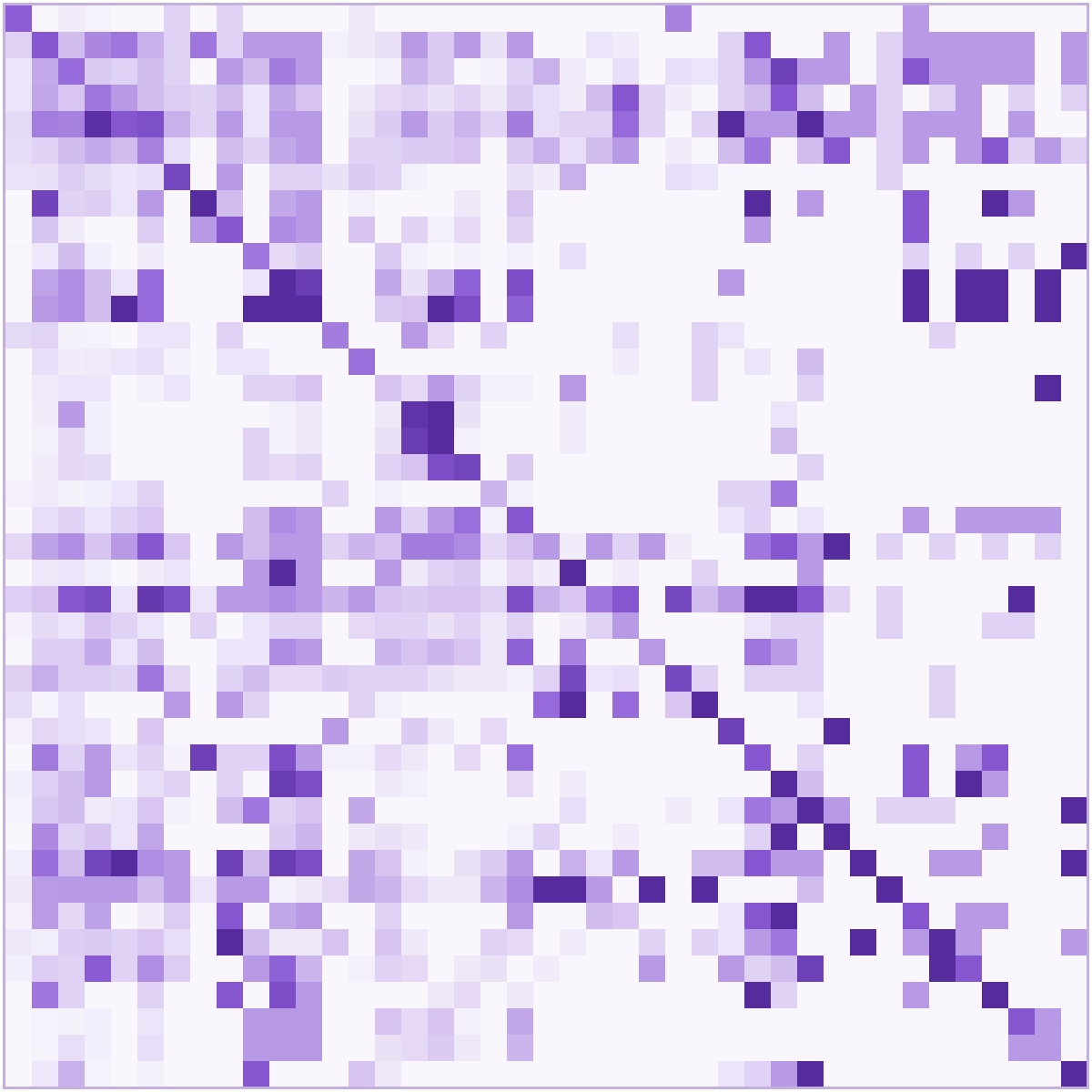}
\end{minipage}\hfill%
\begin{minipage}[b]{0.137\textwidth}
\centering
\makebox[\linewidth][c]{\fontsize{6.8}{8}\selectfont Robometer-4B}\par
\vspace{3pt}
\includegraphics[width=\linewidth]{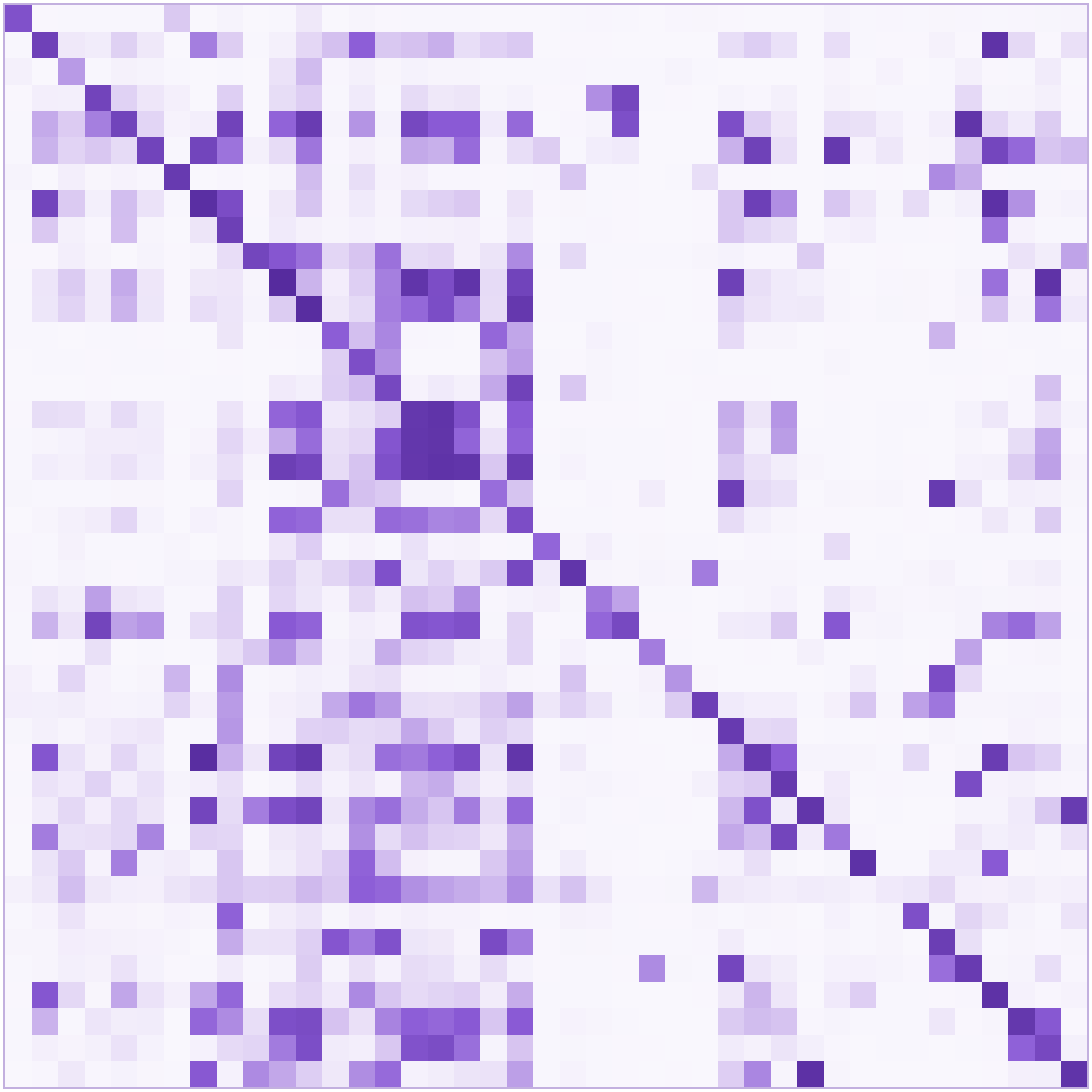}
\end{minipage}\hfill%
\begin{minipage}[b]{0.137\textwidth}
\centering
\makebox[\linewidth][c]{\fontsize{6.8}{8}\selectfont RynnValue-4B}\par
\vspace{3pt}
\includegraphics[width=\linewidth]{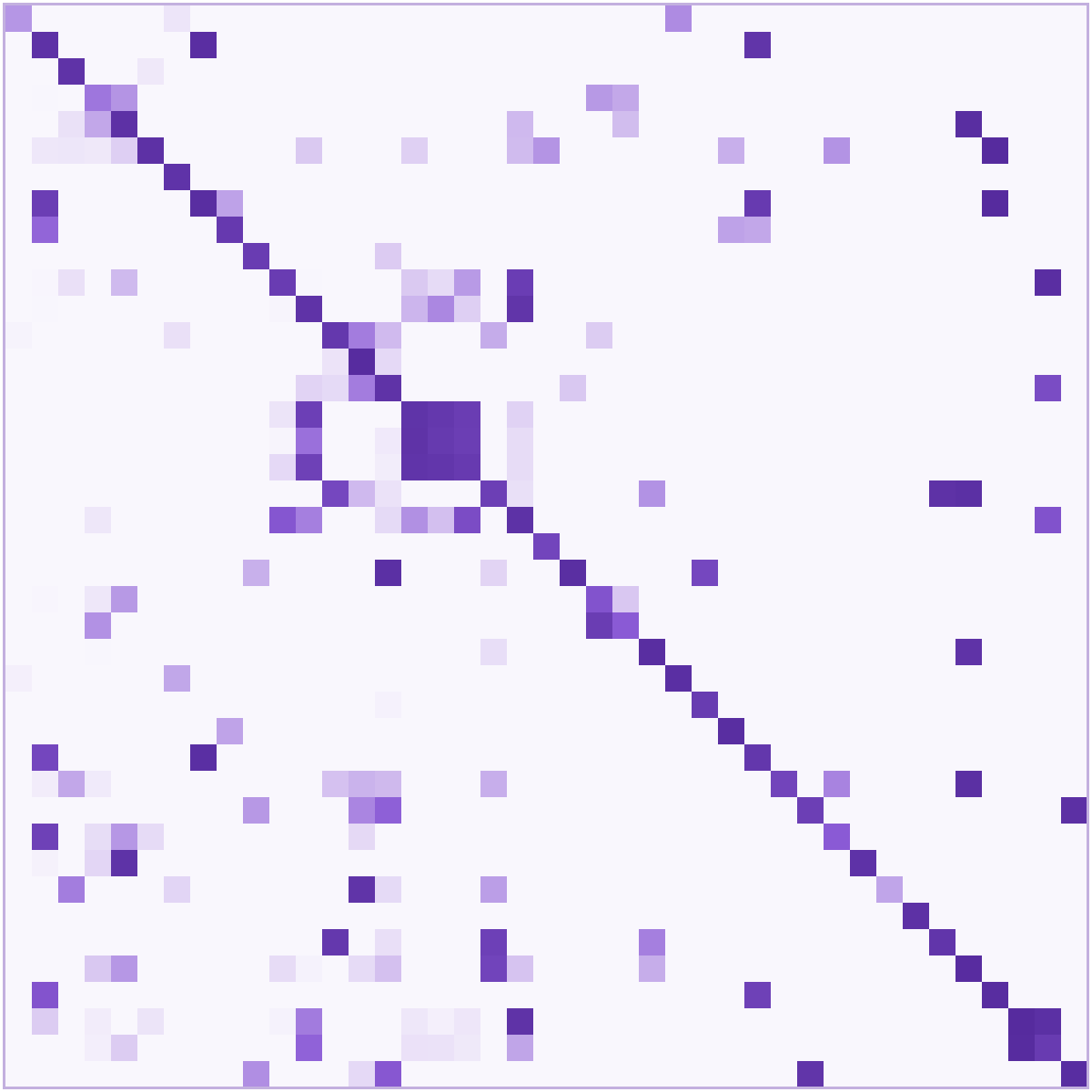}
\end{minipage}\hfill%
\begin{minipage}[b]{0.137\textwidth}
\centering
\makebox[\linewidth][c]{\fontsize{6.8}{8}\selectfont\textbf{TouchMeter}}\par
\vspace{3pt}
\includegraphics[width=\linewidth]{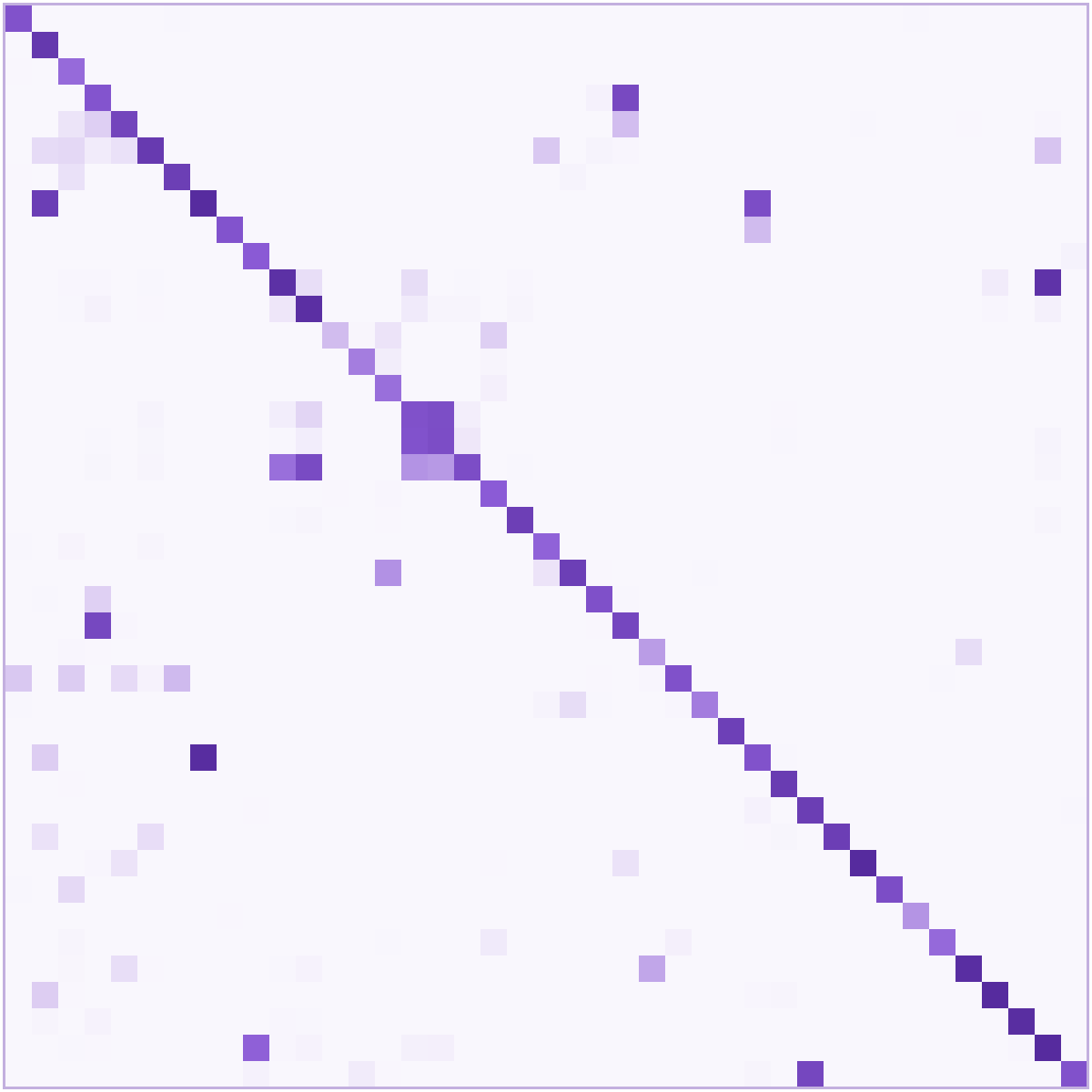}
\end{minipage}
\caption{\textbf{Instruction--trajectory confusion matrices across 41 instructions and 233 RBM-1M-OOD trajectories.}
Columns group trajectories by reference instruction, and each cell shows the mean score of pairing the row instruction with that column (diagonal entries are reference matches), linearly mapped per model from minimum (lightest) to maximum (darkest). A well-grounded model assigns higher scores to matching pairs, producing a sharp diagonal pattern (VLAC-8B appears nearly uniform because per-model min--max scaling stretches around a single extreme low cell). All models are re-evaluated using publicly released weights under a unified protocol.}
\label{fig:lang-video-match}
\end{figure}

\paragraph{Metrics and results.}
\Cref{tab:lang-video-match} scores every individual instruction--trajectory pair prior to any matrix averaging or color scaling using three complementary metrics. \textbf{Top-1 (\%)} ranks all 41 candidates per trajectory, awarding $1/m$ when $m$ candidates tie for the maximum and include the reference and 0 otherwise, averaged within and across tasks. \textbf{AUROC (\%)} measures the probability that a positive pair outscores a negative pair across all pairs with half credit for ties. \textbf{Pearson $\boldsymbol{r}$} measures linear correlation between raw pair scores and binary reference-match labels. TouchMeter leads all three metrics by wide margins, reaching \textbf{90.77\% Top-1}, which improves by +25.81 percentage points over RynnValue-4B and +39.99 points over Robometer-4B, alongside \textbf{98.94\% AUROC} and \textbf{0.69 Pearson $r$}, surpassing RynnValue-4B by +0.23. \Cref{fig:lang-video-match} visualizes the per-task confusion matrices linearly scaled per model from minimum to maximum cell mean, where TouchMeter exhibits the sharpest diagonal concentration and confirms that high progress predictions depend decisively on semantic alignment with the specified instruction.

\begin{table}[htbp]
\centering
\caption{\textbf{Language--video matching on 233 successful RBM-1M-OOD trajectories}~\citep{liang2026robometer} paired with 41 instructions. Metrics are computed over raw individual pair scores prior to matrix averaging or color scaling. Bold denotes the best result per column.}
\label{tab:lang-video-match}
\small
\setlength{\tabcolsep}{8pt}
\renewcommand{\arraystretch}{1.15}
\begin{tabular}{w{l}{6.2cm}w{c}{2.3cm}w{c}{2.4cm}w{c}{2.3cm}}
\toprule
\textbf{Model} & Top-1 (\%) $\uparrow$ & AUROC (\%) $\uparrow$ & Pearson $r\uparrow$ \\
\midrule
VLAC-8B~\citep{zhai2025VLAC} & 36.80 & 77.21 & 0.02 \\
Robo-Dopamine-8B~\citep{tan2025robodopamine} & 13.36 & 63.39 & 0.07 \\
TOPReward~\citep{chen2026topreward} & 25.10 & 86.07 & 0.22 \\
RoboReward-4B~\citep{lee2026roboreward} & 23.66 & 89.25 & 0.26 \\
Robometer-4B~\citep{liang2026robometer} & 50.78 & 96.03 & 0.39 \\
RynnValue-4B~\citep{huang2026rynnvalue} & 64.96 & 95.72 & 0.46 \\
\addlinespace[3pt]
\rowcolor{caTableBlue}
\textbf{TouchMeter (Ours)} & \textbf{90.77} & \textbf{98.94} & \textbf{0.69} \\
\bottomrule
\end{tabular}
\end{table}

\subsection{Offline and Online Policy Improvement}
\label{sec:offline-policy}

We next evaluate whether TouchMeter's progress predictions serve as effective dense rewards for improving frozen robotic policies via both offline and online reinforcement learning on LIBERO~\citep{liu2023libero} and UniVTAC~\citep{chen2026univtac}.

\paragraph{LIBERO latent-noise steering protocol.}
We steer the latent noise space via DSRL~\citep{wagenmaker2025dsrl} over a frozen $\pi_{0.5}$ policy~\citep{intelligence2025pi05} on LIBERO. In offline steering, every reward model relabels the same approximately 100k environment actions per task, and implicit Q-learning~\citep{kostrikov2022iql} runs 100k updates without additional environment interaction using batch size 512, expectile 0.7, inverse temperature 3, and learning rate $3\times 10^{-4}$. Online DSRL re-evaluations reuse evaluation seeds 0--18. Across all LIBERO runs, the frozen base policy predicts ten actions and executes five per chunk, evaluated over 19 episodes per task with a 240-step timeout. Reward definitions match each model's native output: Sparse assigns $-1$ per chunk; Robometer and TouchMeter assign $-1 + p_t$; and RynnValue applies potential-based shaping~\citep{ng1999shaping}, $-1 + 0.01(0.99^5\Phi_{t+1} - \Phi_t)$, where $\Phi$ denotes negative predicted remaining seconds and successful termination receives zero reward.

\paragraph{LIBERO offline and online results.}
\Cref{tab:policy-rewards}(a) compares downstream policy success rates across offline and online LIBERO tasks. Offline, TouchMeter reaches \textbf{78.95\%}, \textbf{89.47\%}, and \textbf{84.21\%} on \emph{Soup basket}, \emph{Butter basket}, and \emph{Wine rack}, surpassing the strongest competing reward by +52.63, +31.58, and +15.79 percentage points, respectively. Notably, Sparse, Robometer, and RynnValue all degrade below the frozen base policy on \emph{Butter basket}, scoring 52.63\% to 57.89\% versus 73.68\%, whereas TouchMeter improves by +15.79 points. Online, TouchMeter achieves \textbf{57.89\%}, \textbf{100.00\%}, and \textbf{100.00\%} on \emph{Milk basket}, \emph{Wine rack}, and \emph{Bowl cabinet}, outperforming the strongest baseline by +26.31, +21.05, and +10.53 percentage points. These consistent gains across both offline and online steering confirm the effectiveness of TouchMeter's progress predictions as dense policy rewards.

\paragraph{UniVTAC offline and online reward steering.}
On UniVTAC~\citep{chen2026univtac}, we steer the 32-dimensional latent variable of a frozen ACT policy~\citep{zhao2023act} while retaining official observation preprocessing and temporal aggregation. ACT predicts 50-step action chunks for a Franka Panda in Isaac Sim 5.1, refreshing observations and inference at every control step with each latent held for at most ten steps. Offline IQL shares 100k collected control steps and 100k updates across all reward groups, while online soft actor-critic~\citep{haarnoja2018sac} uses 100k control steps per task and reward group. As reported in \cref{tab:policy-rewards}(b), TouchMeter outperforms both learned baselines on all three offline tasks at \textbf{42.10\%}, \textbf{31.60\%}, and \textbf{47.40\%}, exceeding Sparse on \emph{Insert tube} and \emph{Lift can} while tying Sparse on \emph{Pull out key}. Online, TouchMeter matches RynnValue's top performance across all three tasks at \textbf{42.10\%}, \textbf{31.60\%}, and \textbf{42.10\%}, while outperforming Sparse and Robometer on every task.

\begin{table}[htbp]
\centering
\caption{\textbf{Per-task policy success rate (\%, $\uparrow$) on LIBERO and UniVTAC with frozen base policies.}
Each LIBERO task is evaluated over 19 episodes; \emph{Before RL} is evaluated under each setting's respective rollout protocol.}
\label{tab:policy-rewards}
\small
\setlength{\tabcolsep}{6pt}
\renewcommand{\arraystretch}{1.12}

\textbf{(a) LIBERO}~\citep{liu2023libero}: \textbf{frozen $\pi_{0.5}$}~\citep{intelligence2025pi05}\par\vspace{4pt}
\begin{tabular}{w{l}{5.0cm}*{6}{w{c}{1.45cm}}}
\toprule
& \multicolumn{3}{c}{Offline} & \multicolumn{3}{c}{Online} \\
\cmidrule(lr){2-4}\cmidrule(lr){5-7}
\textbf{Reward} & \shortstack{\strut Soup\\\strut basket} & \shortstack{\strut Butter\\\strut basket} & \shortstack{\strut Wine\\\strut rack} & \shortstack{\strut Milk\\\strut basket} & \shortstack{\strut Wine\\\strut rack} & \shortstack{\strut Bowl\\\strut cabinet} \\
\midrule
Before RL & 15.79 & 73.68 & 52.63 & 21.05 & 57.89 & 78.95 \\
\midrule
Sparse & 21.05 & 52.63 & 68.42 & 10.53 & 78.95 & 84.21 \\
Robometer~\citep{liang2026robometer} & 26.32 & 57.89 & 63.16 & 31.58 & 42.11 & 78.95 \\
RynnValue~\citep{huang2026rynnvalue} & 15.79 & 57.89 & 57.89 & 31.58 & 73.68 & 89.47 \\
\rowcolor{caTableBlue}
\textbf{TouchMeter (Ours)} & \textbf{78.95} & \textbf{89.47} & \textbf{84.21} & \textbf{57.89} & \textbf{100.00} & \textbf{100.00} \\
\bottomrule
\end{tabular}

\vspace{10pt}

\textbf{(b) UniVTAC}~\citep{chen2026univtac}: \textbf{frozen ACT}~\citep{zhao2023act}\par\vspace{4pt}
\begin{tabular}{w{l}{5.0cm}*{6}{w{c}{1.45cm}}}
\toprule
& \multicolumn{3}{c}{Offline} & \multicolumn{3}{c}{Online} \\
\cmidrule(lr){2-4}\cmidrule(lr){5-7}
\textbf{Reward} & \shortstack{\strut Insert\\\strut tube} & \shortstack{\strut Lift\\\strut can} & \shortstack{\strut Pull out\\\strut key} & \shortstack{\strut Insert\\\strut tube} & \shortstack{\strut Lift\\\strut can} & \shortstack{\strut Pull out\\\strut key} \\
\midrule
Before RL & 31.60 & 15.80 & 31.60 & 31.60 & 15.80 & 31.60 \\
\midrule
Sparse & 36.80 & 21.10 & 47.40 & 36.80 & 21.10 & 31.60 \\
Robometer~\citep{liang2026robometer} & 36.80 & 15.80 & 42.10 & 31.60 & 21.10 & 31.60 \\
RynnValue~\citep{huang2026rynnvalue} & 31.60 & 26.30 & 36.80 & 42.10 & 31.60 & 42.10 \\
\rowcolor{caTableBlue}
\textbf{TouchMeter (Ours)} & \textbf{42.10} & \textbf{31.60} & \textbf{47.40} & \textbf{42.10} & \textbf{31.60} & \textbf{42.10} \\
\bottomrule
\end{tabular}
\end{table}

\section{Ablations, Event Diagnostics, and Qualitative Analysis}
\label{sec:ablations-chapter}

While \cref{sec:benchmarks} evaluates publicly released checkpoints at the system level, this section isolates the causal contributions of TouchMeter's architectural and supervision components under controlled conditions. We present within-architecture ablations on RBM-EVAL in \cref{sec:ablations}, controlled optical tactile conditioning under minimal visual motion in \cref{sec:tactile-cond}, real-robot contact-localization and countdown diagnostics for K and D in \cref{sec:event-tactile}, and qualitative trajectory analyses in \cref{sec:qualitative}.

\subsection{Controlled Architecture and Supervision Ablations}
\label{sec:ablations}
\label{sec:progress-ablation}

\paragraph{Architecture and supervision ablations on RBM-EVAL.}
\Cref{tab:touchmeter-ablation} breaks down OOD Kendall's $\tau_a$ across all six RBM-EVAL OOD subsets while holding the Qwen3.5-4B backbone and training corpus fixed. Full TouchMeter attains the highest macro-average score of \textbf{0.744}, leading three of the six subsets outright on USC Koch at 0.451, USC Trossen at 0.778, and USC xArm at 0.861, while maintaining balanced ranking accuracy across every embodiment. Removing TBE lowers the macro average by 0.026 to 0.718, marked by a sharp drop of 0.292 on USC Trossen from 0.778 to 0.486 alongside declines on USC xArm from 0.861 to 0.833 and USC Koch from 0.451 to 0.440. Although the variant without TBE edges ahead on MIT Franka and UTD SO101, incorporating TBE's dense spatio-temporal representations prevents cross-embodiment collapse on harder subsets and yields the strongest overall generalization.

Atop the $-$ TBE baseline at 0.718, every auxiliary supervision objective contributes a clear, monotonic gain to OOD trajectory ranking. Removing interaction-keyframe supervision drops the macro average by \textbf{0.103} to 0.615, or 0.129 below full TouchMeter, with steep regressions on USC Koch from 0.440 to 0.184, UTD SO101 from 0.933 to 0.733, MIT Franka from 0.738 to 0.633, and USC Trossen from 0.486 to 0.417. This confirms that anchoring representations to discrete physical transitions improves trajectory ranking even under RGB-only inputs. Removing auxiliary language supervision reduces the macro average by \textbf{0.119} to 0.599, or 0.145 below full TouchMeter, degrading five of the six subsets, most sharply on USC Trossen from 0.486 to 0.250, USC Koch from 0.440 to 0.211, USC Franka from 0.875 to 0.750, MIT Franka from 0.738 to 0.632, and USC xArm from 0.833 to 0.750. This confirms that structured execution descriptions and completion supervision strengthen OOD semantic generalization. Finally, removing time-to-event countdown supervision triggers the steepest overall collapse of \textbf{0.201} down to 0.517, or 0.227 below full TouchMeter, driving USC Koch down to 0.072, USC Trossen to 0.069, and MIT Franka to 0.453. Dense, continuous inter-event countdown supervision is thus the strongest temporal regularizer for structuring progress between sparse interactions. Combining TBE's dense spatio-temporal features with joint P, K, D, and language supervision therefore delivers the highest and most balanced OOD ranking across all six benchmarks.

\begin{table}[htbp]
\centering
\caption{\textbf{Controlled ablation study on RBM-EVAL OOD trajectory ranking (Kendall's $\boldsymbol{\tau_a}$ $\uparrow$)}~\citep{liang2026robometer}.
All variants share the same Qwen3.5-4B backbone and training corpus under RGB-only evaluation; supervision ablations ($-$ lang, $-$ K, $-$ D) are applied atop the $-$ TBE baseline. We report per-source scores across all six OOD subsets and their macro average. Bold denotes the best result per column.}
\label{tab:touchmeter-ablation}
\small
\setlength{\tabcolsep}{5.5pt}
\renewcommand{\arraystretch}{1.15}
\begin{tabular}{lccccccc}
\toprule
\textbf{Variant} &
\shortstack{\strut\textbf{MIT}\\\strut\textbf{Franka}} &
\shortstack{\strut\textbf{USC}\\\strut\textbf{Franka}} &
\shortstack{\strut\textbf{USC}\\\strut\textbf{Koch}} &
\shortstack{\strut\textbf{USC}\\\strut\textbf{Trossen}} &
\shortstack{\strut\textbf{USC}\\\strut\textbf{xArm}} &
\shortstack{\strut\textbf{UTD}\\\strut\textbf{SO101}} &
\shortstack{\strut\textbf{Macro}\\\strut\textbf{Avg}} \\
\midrule
\rowcolor{caTableBlue}
\textbf{TouchMeter (Ours)} & 0.654 & 0.851 & \textbf{0.451} & \textbf{0.778} & \textbf{0.861} & 0.867 & \textbf{0.744} \\
$-$ TBE & \textbf{0.738} & 0.875 & 0.440 & 0.486 & 0.833 & 0.933 & 0.718 \\
$-$ TBE $-$ lang & 0.632 & 0.750 & 0.211 & 0.250 & 0.750 & \textbf{1.000} & 0.599 \\
$-$ TBE $-$ K & 0.633 & \textbf{0.917} & 0.184 & 0.417 & 0.806 & 0.733 & 0.615 \\
$-$ TBE $-$ D & 0.453 & 0.833 & 0.072 & 0.069 & 0.806 & 0.867 & 0.517 \\
\bottomrule
\end{tabular}
\end{table}

\begin{figure}[htbp]
  \centering
  \includegraphics[width=\linewidth,height=0.86\textheight,keepaspectratio]{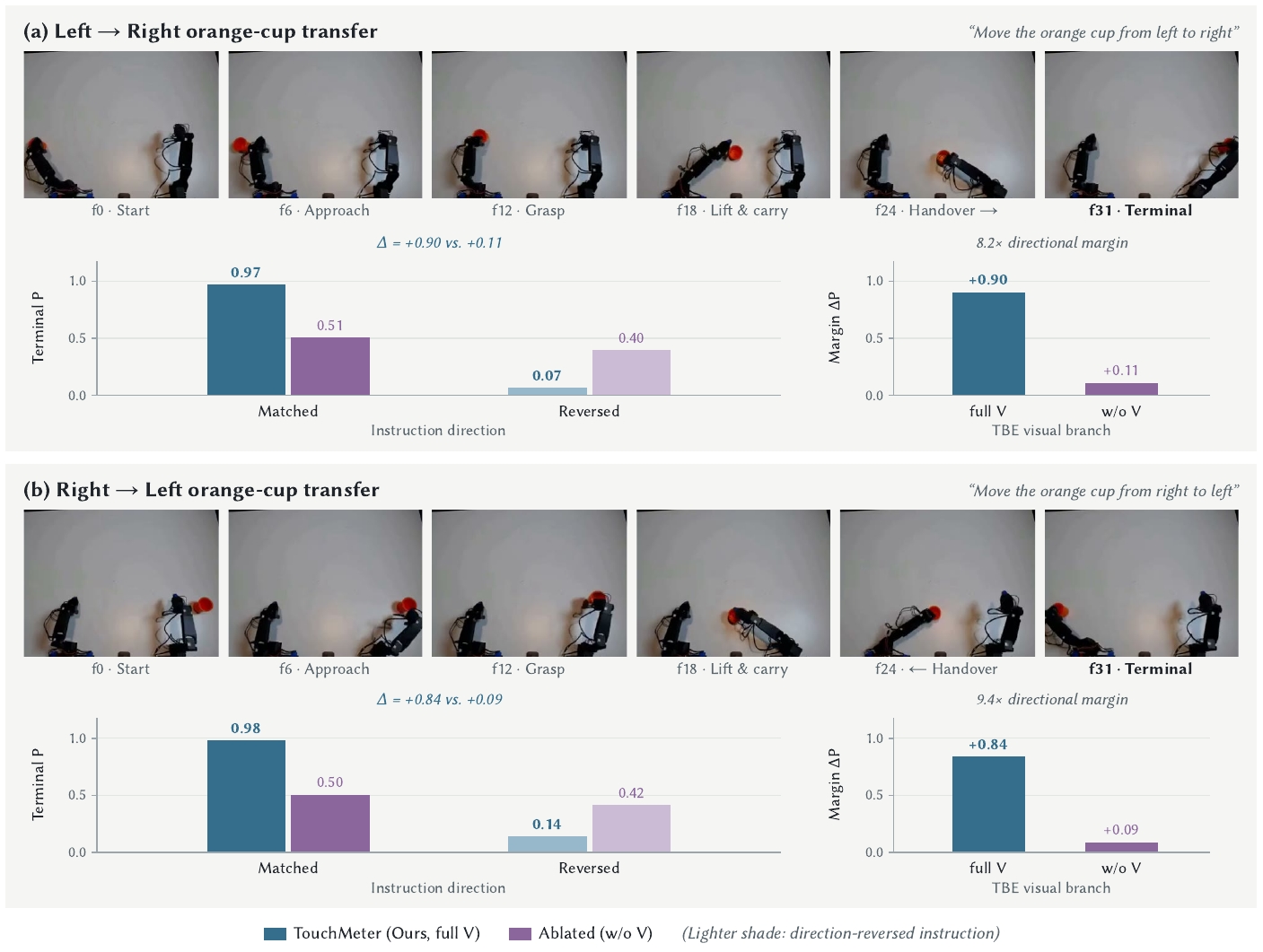}
  \caption{\textbf{Controlled inference-time ablation of the TBE visual branch on mirrored orange-cup transfers.}
  Top of each panel: six sequential frames (f0--f31) spanning start, grasp, transport, and placement for (a) \emph{left-to-right} and (b) \emph{right-to-left} transfers. Bottom: terminal progress $P$ at f31 under matched versus direction-reversed instructions and corresponding directional separation margins $\Delta P$ for full TouchMeter (blue, \emph{full V}) and with TBE visual tokens disabled (plum, \emph{w/o V}), holding backbone RGB identical. Reported $\Delta P$ margins are computed prior to two-decimal rounding.}
  \label{fig:vg-ablation}
\end{figure}

\paragraph{Controlled inference-time ablation of TBE's visual branch.}
To test directly \emph{why} TBE's visual branch boosts RGB-only evaluation despite the backbone already processing RGB frames, \cref{fig:vg-ablation} conducts a controlled inference-time ablation on two mirrored orange-cup transfers: left-to-right, instructed as \emph{``Move the orange cup from left to right''}, and right-to-left, instructed as \emph{``Move the orange cup from right to left''}. Each trajectory is evaluated at its terminal frame f31 under both its matched instruction and the direction-reversed counterfactual instruction, holding the backbone RGB tokens and all model weights identical between full TouchMeter and the variant with TBE's visual tokens disabled, labeled \emph{w/o V}. Because both rollouts share identical object appearance and grasp--transport--release kinematics, separating matched from reversed prompts requires binding start-to-end object displacement to directional language rather than relying on coarse motion cues. Full TouchMeter cleanly scores matched instructions near unity at 0.97 and 0.98 and suppresses reversed ones near zero at 0.07 and 0.14, yielding decisive margins of \textbf{+0.90} and \textbf{+0.84}. Disabling TBE's visual branch collapses matched and reversed predictions into nearly indistinguishable mid-range values of 0.51 versus 0.40 and 0.50 versus 0.42, shrinking the directional margins to +0.11 and +0.09 as computed prior to two-decimal rounding, an \textbf{8.8$\times$} mean reduction. This controlled contrast confirms that TBE's visual pathway injects essential spatial-directional interaction grounding rather than redundant visual capacity.

\subsection{Optical Tactile Conditioning under Minimal Visual Motion}
\label{sec:tactile-cond}

\begin{figure}[!htbp]
  \centering
  \includegraphics[width=\linewidth,height=0.68\textheight,keepaspectratio]{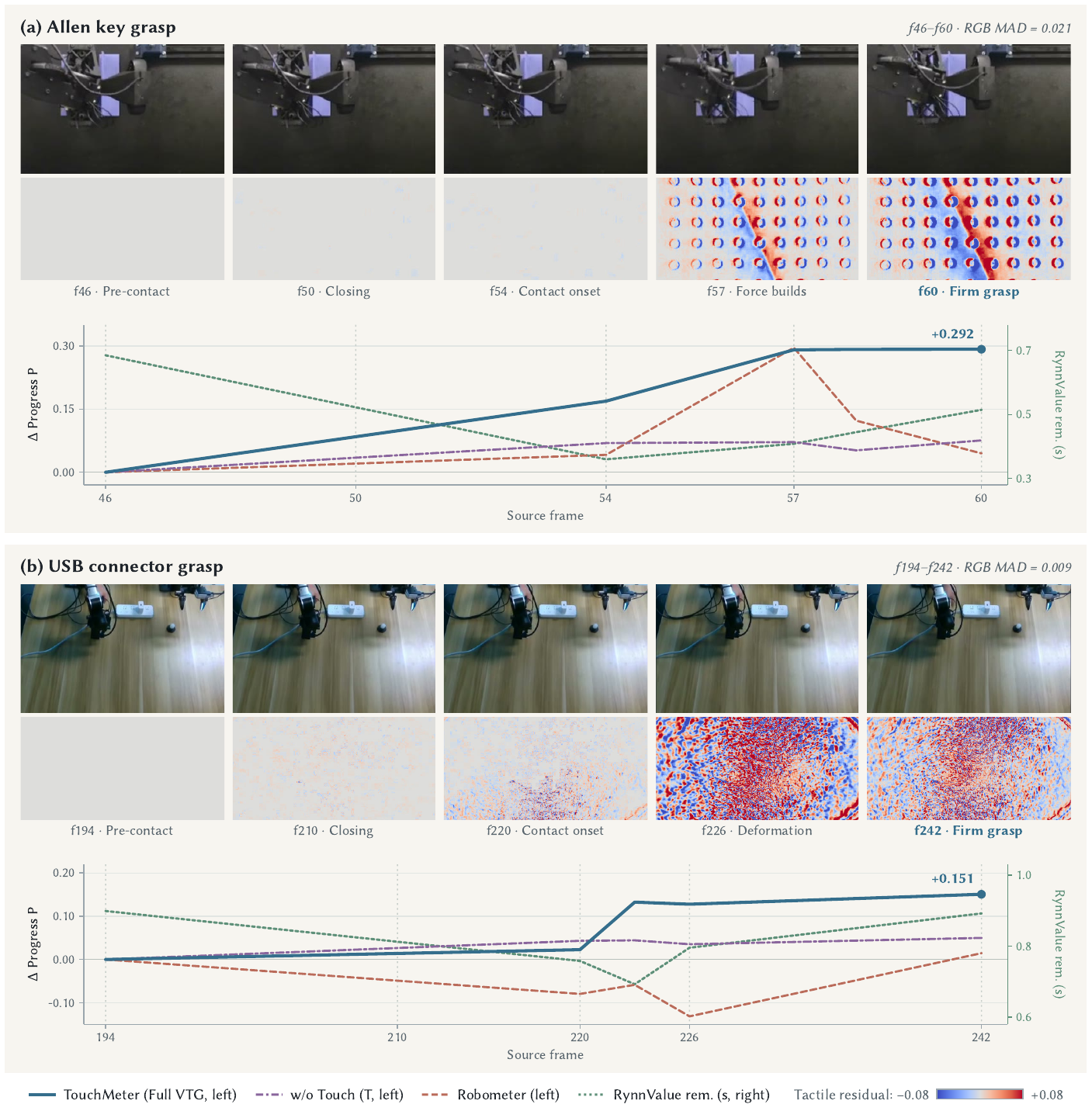}
  \caption{\textbf{Controlled optical tactile conditioning during low-RGB-motion grasp acquisition.}
  Top rows of each panel: five aligned third-person RGB frames and synchronized optical tactile residual maps on a shared coolwarm scale ($[-0.08, +0.08]$), showing progressive contact imprints despite minimal visual displacement. Bottom: net progress change ($\Delta P$, left axis) comparing \emph{Full VTG} against \emph{w/o Touch}, which ablates the optical tactile stream $T$ while keeping RGB $V$ and gripper $G$ fixed, and Robometer, alongside RynnValue native remaining time in seconds (right axis; shorter indicates closer completion).}
  \label{fig:tactile-response}
\end{figure}

Complementing the RGB-only ablation above, \cref{fig:tactile-response} tests the other half of TBE's bridge: how optical tactile input affects progress estimation when external RGB frames exhibit minimal motion. During fine grasp acquisition of an Allen key across f46--f60 and a USB connector across f194--f242, top RGB frames remain nearly static while the paired optical tactile residual maps directly beneath reveal crisp contact imprints as grasp force builds. Holding RGB and gripper state strictly identical, providing optical tactile frames turns these deformation cues into strong net progress gains of \textbf{+0.292} and \textbf{+0.151}, exceeding the tactually ablated variant \emph{w/o Touch} at +0.076 and +0.050 by \textbf{3.84$\times$} and \textbf{3.02$\times$}. In contrast, Robometer yields minimal net progress of +0.045 and +0.015 with transient oscillation on the Allen key, and RynnValue's native remaining time, where shorter indicates closer completion, moves inconsistently with contact formation, dipping mid-window from 0.69 to 0.36\,s and from 0.90 to 0.69\,s before lengthening back as contact imprints sharpen to end at 0.51\,s and 0.89\,s. Optical tactile conditioning thus resolves subtle physical grasp milestones that remain largely invisible to RGB-only models.

\FloatBarrier

\subsection{Interaction-Event Localization and Countdown Forecasting}
\label{sec:event-tactile}

To complement the aggregate progress benchmarks above, we directly inspect the physical calibration of TouchMeter's two auxiliary event heads, keyframe localization (K) and next-event countdown prediction (D), on real-robot manipulation sequences.

\begin{figure}[!htbp]
  \centering
  \includegraphics[width=\linewidth,height=0.66\textheight,keepaspectratio]{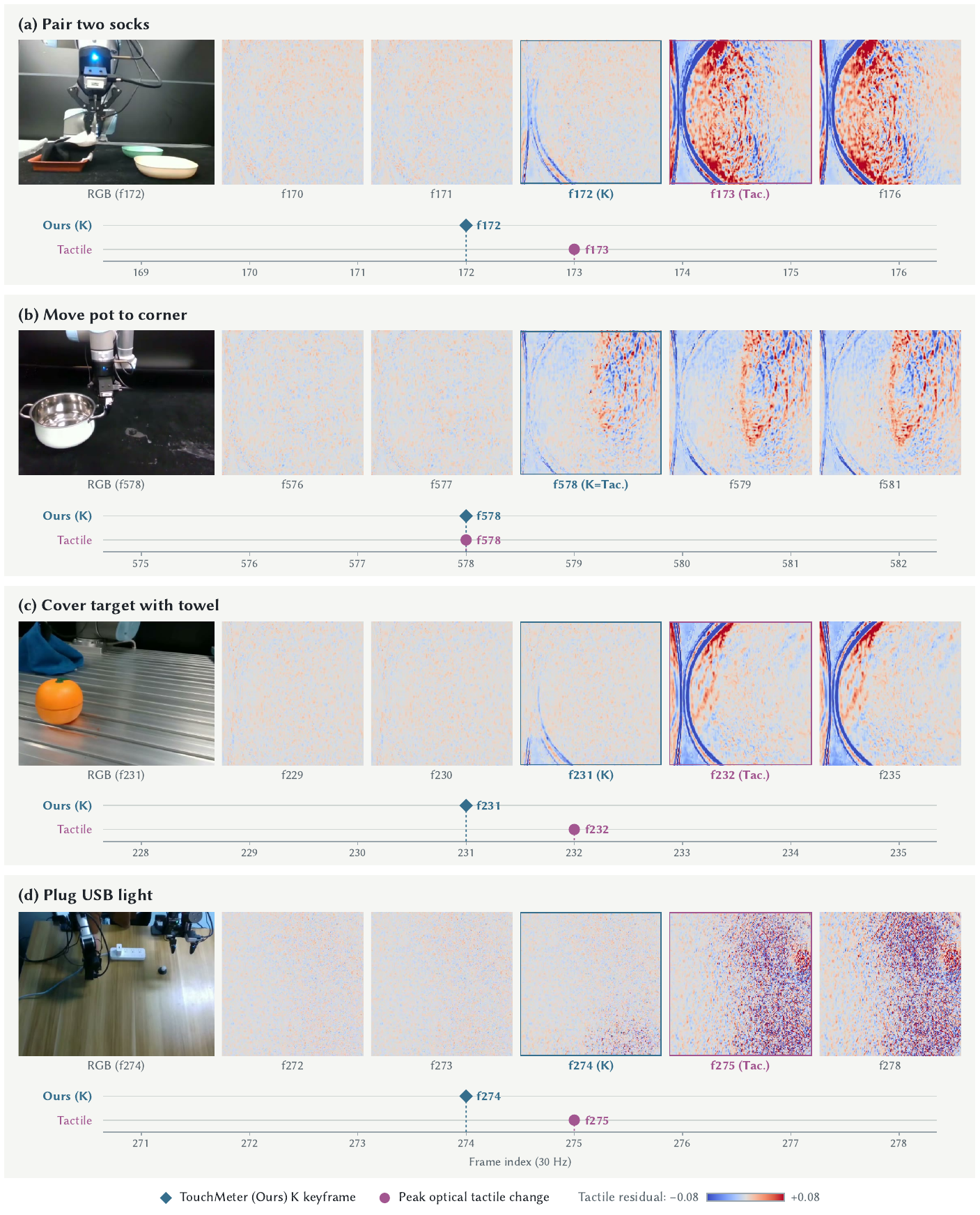}
  \caption{\textbf{Keyframe localization (K head) aligned with optical tactile contact onset across four real-robot tasks.}
  Top of each panel: third-person RGB frame at the predicted K keyframe followed by five sequential left-wrist optical tactile residual frames on a shared color scale. Bottom: local 30\,Hz frame timeline comparing TouchMeter's predicted K keyframe (blue diamond) against peak frame-to-frame optical tactile change (plum circle), matching within 0--1 frames across all four tasks.}
  \label{fig:keyframes}
\end{figure}

\paragraph{Localizing physical contact onset.}
To verify that predicted K keyframes align with genuine physical contact rather than coarse arm motion, \cref{fig:keyframes} compares TouchMeter's predicted K keyframe against the sharpest frame-to-frame change in the synchronized left-wrist optical tactile stream across four real-robot tasks spanning deformable and rigid objects: \emph{pair two socks}, \emph{move pot to corner}, \emph{cover target with towel}, and \emph{plug USB light}. Across all four tasks, K lands tightly on the emergence of physical contact imprints. On \emph{move pot to corner} in panel~(b), the tactile residual stays flat through f577 and forms a clear handle-contact texture at f578, where TouchMeter's K head aligns on the exact same frame. On the remaining three tasks, K triggers at initial contact onset, precisely one frame, or approximately 33\,ms at 30\,Hz, before peak tactile deformation: a fine contact ridge appears at f172 just before broad fabric contact at f173 on \emph{pair two socks}~(a), initial cloth contact emerges at f231 right before the curved imprint at f232 on \emph{cover target with towel}~(c), and lower-right connector contact begins at f274 immediately before full engagement at f275 on \emph{plug USB light}~(d).

\FloatBarrier

\begin{figure}[!htbp]
  \centering
  \includegraphics[width=\linewidth,height=0.72\textheight,keepaspectratio]{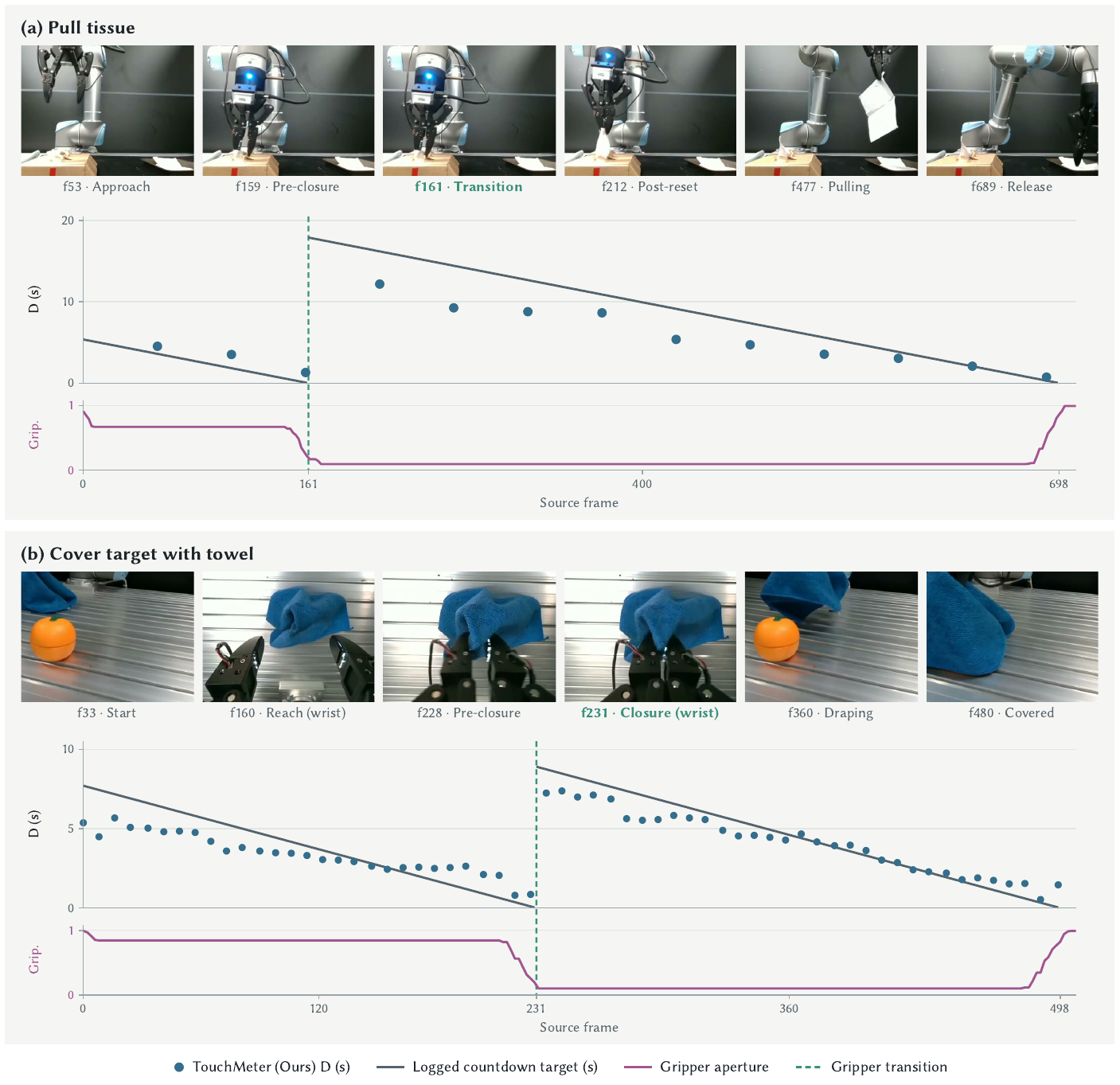}
  \caption{\textbf{Event countdown predictions (D head) aligned with physical gripper transitions.}
  Top of each panel: six representative frames spanning pre-closure, transition, and post-reset phases. Middle: TouchMeter D predictions in seconds (blue dots) versus logged sawtooth targets (slate line). Bottom: synchronized normalized gripper aperture confirming that predicted resets coincide tightly with physical gripper closures at f161 and f231.}
  \label{fig:countdown}
\end{figure}

\paragraph{Continuous next-event countdown prediction.}
Unlike progress-only reward models, TouchMeter also forecasts physical time in seconds until the next interaction event via its D head. As illustrated in \cref{fig:countdown}, TouchMeter produces coherent sawtooth countdown curves on both \emph{pull tissue} and \emph{cover target with towel}: predictions descend smoothly toward zero approaching gripper closure and jump sharply upward across the dashed transition boundaries at f161 and f231, matching the synchronized gripper-aperture drops directly below. On the long $\approx$18\,s post-reset segment of \emph{pull tissue}, early predictions modestly underestimate the distant horizon at roughly 12.4\,s versus 16\,s before converging tightly to the ground-truth slope from roughly f400 through f698; on \emph{cover target with towel}, D tracks both pre- and post-closure countdown slopes closely across nearly 500 frames.

\FloatBarrier

\subsection{Qualitative Analysis of Manipulation Trajectories}
\label{sec:qualitative}

Finally, to illustrate why TouchMeter produces superior OOD rankings and policy rewards in practice, we compare full trajectory traces against Robometer~\citep{liang2026robometer} and RynnValue~\citep{huang2026rynnvalue}. Every model is plotted strictly in its native output space: $[0, 1]$ progress $P$ on the left axis for TouchMeter and Robometer, and predicted remaining time in seconds on the right axis for RynnValue, where shorter time indicates closer completion.

\begin{figure}[!htbp]
  \centering
  \includegraphics[width=\linewidth,height=0.53\textheight,keepaspectratio]{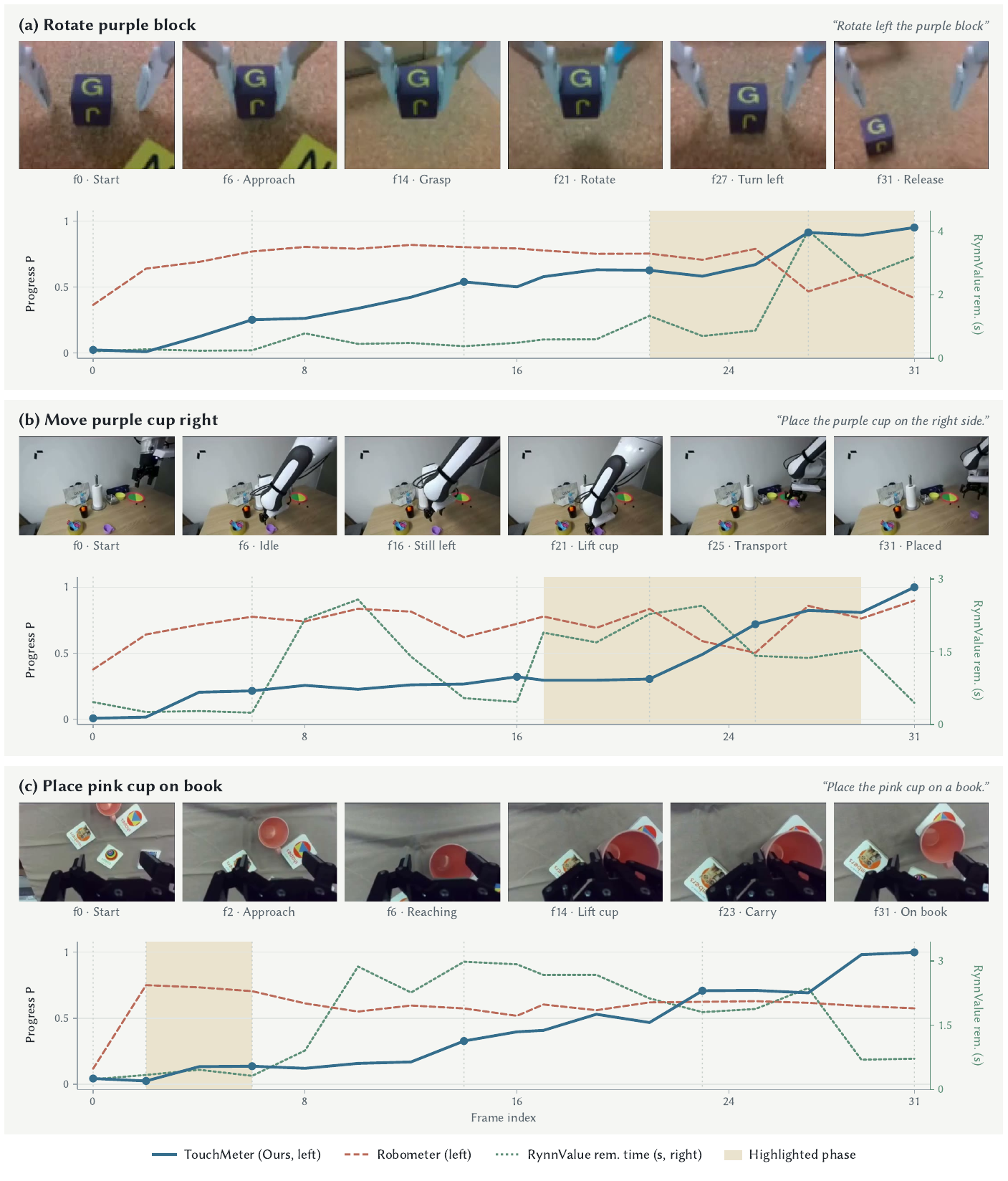}
  \caption{\textbf{Progress tracking along three successful manipulation trajectories.}
  Top of each panel: six full-width execution frames spanning approach, grasp, transport, and placement. Bottom: native model outputs---$[0, 1]$ progress $P$ on the left axis (TouchMeter, Robometer) and RynnValue native remaining time in seconds on the right axis, where shorter indicates closer completion. Tan bands highlight diagnostic intervals where baselines diverge from physical task advancement: (a) late rotation and release (f21--f31), (b) mid-task transport (f17--f29), and (c) pre-contact approach (f2--f6).}
  \label{fig:success-progress}
\end{figure}

\paragraph{Stage-wise progress tracking on successful executions.}
\Cref{fig:success-progress} compares temporal profiles across three successful rollouts. On \emph{move purple cup right}~(b) and \emph{place pink cup on book}~(c), early frames consist solely of pre-contact approach motion: TouchMeter remains near zero until object manipulation begins, rises smoothly through transport, and converges cleanly near 1.0 upon placement, whereas Robometer jumps above 0.64--0.75 at frame 2 and oscillates mid-transport. RynnValue exhibits counter-intuitive remaining-time inversions, predicting under 1\,s remaining before lifting either cup before jumping upward to 2.5--3.0\,s mid-transport as the robot actually approaches the goal. On \emph{rotate purple block}~(a), TouchMeter climbs monotonically across rotation and release, whereas Robometer drops sharply to $\approx$0.42 near release and RynnValue spikes from under 1\,s to $\approx$4\,s right as the block completes rotation, leaving over 3\,s remaining at the final frame despite task completion.

\FloatBarrier

\begin{figure}[!htbp]
  \centering
  \includegraphics[width=\linewidth,height=0.62\textheight,keepaspectratio]{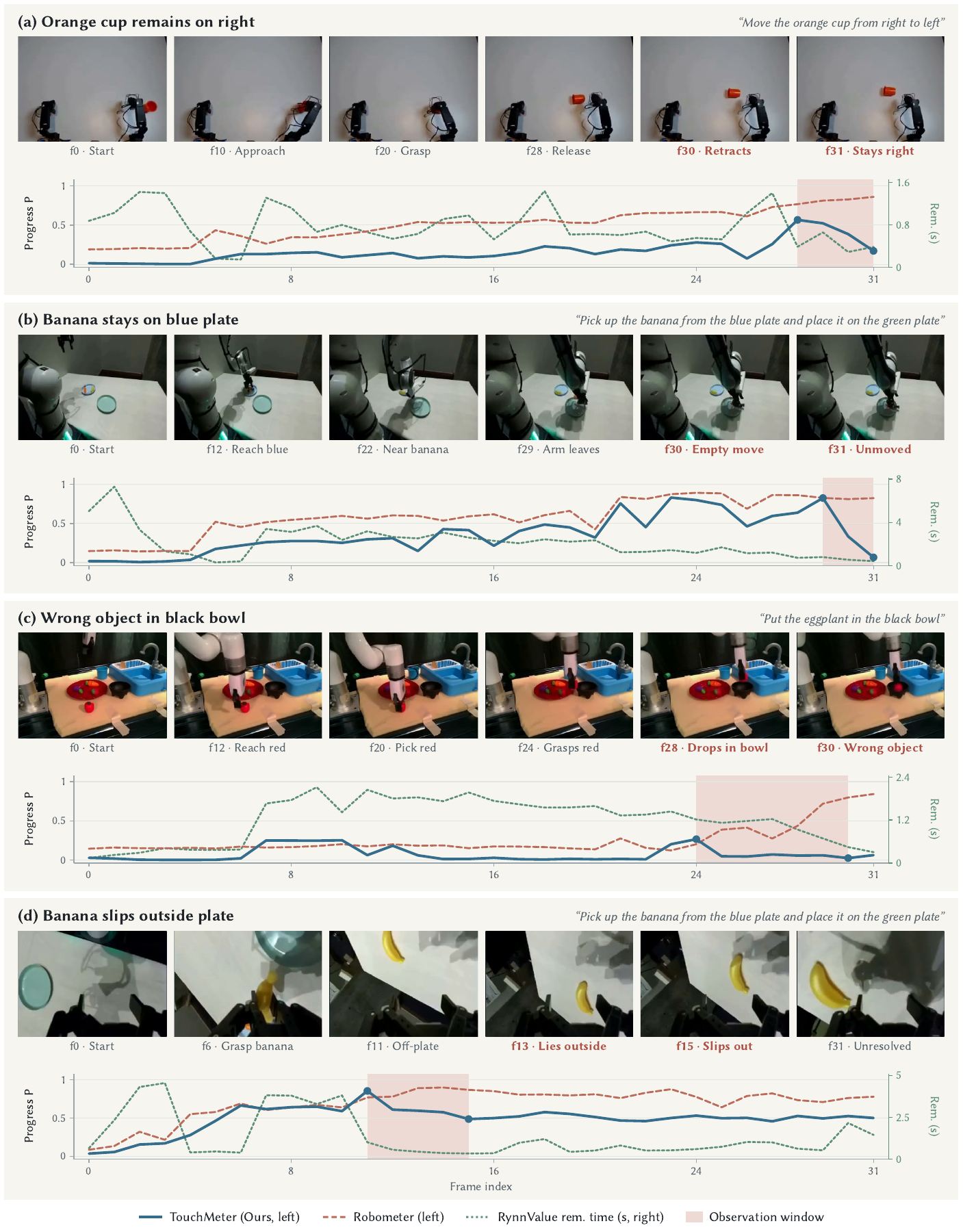}
  \caption{\textbf{Failure detection across four incomplete and setback trajectories.}
  Top of each panel: six full-width execution frames spanning pre- through post-fault stages. Bottom: native model outputs---$[0, 1]$ progress $P$ on the left axis, RynnValue remaining time in seconds on the right axis, and rose-shaded fault observation windows. TouchMeter revises progress downward across every fault window, whereas Robometer remains high or rises and RynnValue shortens its countdown toward zero despite unresolved failures.}
  \label{fig:setbacks}
\end{figure}

\paragraph{Failure detection and setback reversal.}
A dependable reward model must revise progress downward immediately when execution stalls, manipulates the wrong object, or loses grasp control. \Cref{fig:setbacks} inspects four representative failure modes across rose-shaded fault windows. When the gripper releases without relocating the orange cup in panel~(a) or withdraws leaving the banana untouched on the blue plate in panel~(b), TouchMeter drops sharply across the fault window to 0.17 and 0.08, whereas Robometer stays above 0.80 and RynnValue counts down toward zero as though completed. When an incorrect red object is placed into the black bowl while the instructed eggplant remains untouched in panel~(c), TouchMeter suppresses progress toward zero as the error unfolds, while Robometer surges above 0.78 and RynnValue counts down to $\approx$0.25\,s. Likewise, when a grasped banana slips outside the target plate in panel~(d), TouchMeter reflects the setback immediately across f10--f15, whereas Robometer remains persistently high and RynnValue drops near zero rather than lengthening its recovery horizon. Across all four cases, the baselines appear heavily driven by elapsed arm motion rather than verified physical goal state.

\FloatBarrier

\begin{figure}[!hb]
  \centering
  \includegraphics[width=\linewidth,height=0.69\textheight,keepaspectratio]{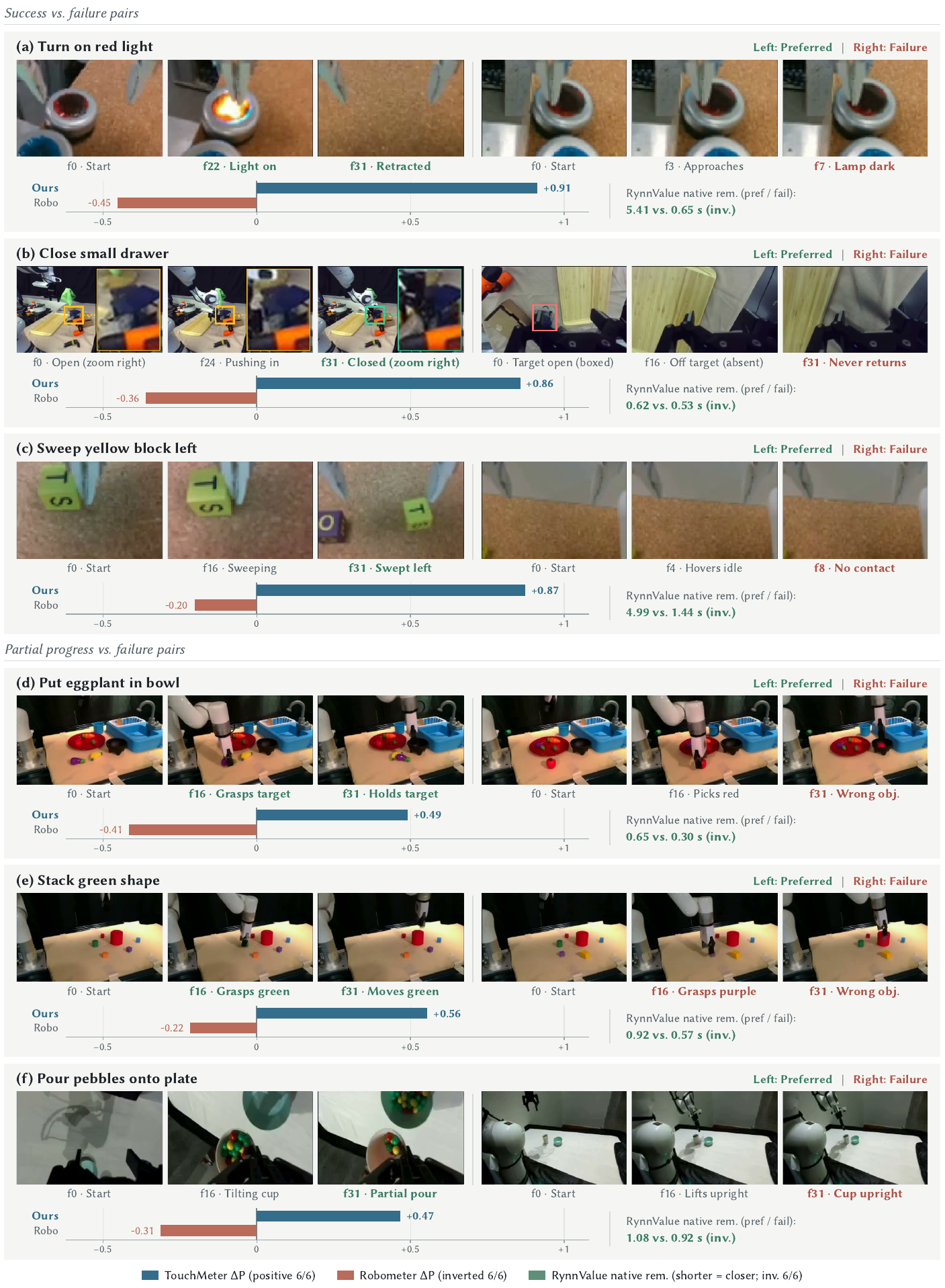}
  \caption{\textbf{Within-task failure separation across six matched trajectory pairs.}
  Panels a--c compare success against failure and panels d--f compare partial progress against failure. Each pair shows three preferred frames on the left and three failed frames on the right, followed by terminal progress margins $\Delta P = P_{\mathrm{pref}} - P_{\mathrm{fail}}$ and RynnValue remaining time in seconds, where shorter indicates closer completion. TouchMeter separates all 6/6 pairs positively, whereas both baselines invert all 6/6.}
  \label{fig:ranking}
\end{figure}

\paragraph{Within-task terminal failure separation.}
To test discrimination under identical task instructions, \cref{fig:ranking} compares six matched trajectory pairs spanning \emph{success vs.\ failure} (a--c) and \emph{partial progress vs.\ failure} (d--f). On full-completion pairs, comparing an illuminated red lamp against an unlit switch, a closed blue drawer against a failed rollout that drifts away from the open drawer, and a swept yellow block against an unmoved block, TouchMeter assigns wide positive margins $\Delta P \in [+0.86, +0.91]$ to every completed rollout. In contrast, Robometer scores every failure higher with $\Delta P \in [-0.45, -0.20]$, and RynnValue predicts longer remaining time for completed rollouts than for failures, such as 5.41\,s versus 0.65\,s on the red lamp and 4.99\,s versus 1.44\,s on the swept block. The exact same separation holds on partial-progress pairs: TouchMeter favors goal-aligned grasps of the eggplant and green shape as well as partial pebble pouring with $\Delta P \in [+0.47, +0.56]$, while both baselines invert all three pairs by scoring wrong-object or idle failures higher.

\clearpage

\section{Related Work}
\label{sec:related}

\paragraph{Robotic reward and value models.}
Visual reward and value models score robotic execution from observation histories and language instructions, broadly following two paradigms. Specialized reward architectures learn progress predictors from pretrained vision-language representations~\citep{zhang2025rewind} or estimate stage-conditioned values with dedicated temporal models~\citep{chen2026sarm2}. A more recent line adapts multimodal large language models (MLLMs) to robotic evaluation via terminal completion rating~\citep{lee2026roboreward}, zero-shot prefix token probabilities~\citep{chen2026topreward}, pairwise progress estimation and trajectory comparisons~\citep{zhai2025VLAC,liang2026robometer}, temporal-distance prediction~\citep{huang2026rynnvalue}, reference-based progress reasoning~\citep{zhang2026progresslm}, and discretized process rewards~\citep{tan2025robodopamine}. Despite strong progress on RGB benchmarks, these methods rely exclusively on visual observations and coarse trajectory-level or temporal-distance supervision, leaving the timing and physical reality of intermediate contact transitions implicit. TouchMeter directly addresses this gap by coupling task-progress estimation (P) with explicit interaction-event localization (K), continuous time-to-next-event countdowns (D), and modality-flexible physical interaction features.

\paragraph{Tactile and multimodal interaction representations.}
Optical tactile representation learning captures local contact geometry, slip, and force dynamics that are difficult to observe from external cameras alone. Sparsh~\citep{higuera2024sparsh} learns optical tactile features via self-supervision, AnyTouch~2~\citep{feng2026anytouch2} models interaction dynamics through cross-frame deformation and force-aware objectives, T3~\citep{zhao2025t3} shares a transformer trunk across sensor-specific encoders and task decoders, UniVTAC~\citep{chen2026univtac} couples simulated visuo-tactile data with representation learning and closed-loop manipulation benchmarks, and FTP-1~\citep{yuan2026ftp1} unifies image-, array-, and state-based tactile observations through morphology-aware tokens for policy learning. While effective for tactile perception and policy conditioning, these encoders are trained separately from instruction-conditioned reward modeling and generally assume tactile inputs are present at test time. Our Tactile Bridge Encoder (TBE) instead uses modality-subset pretraining over visual, optical tactile, and gripper-state streams, allowing TouchMeter to exploit rich tactile cues when available while retaining an interaction-grounded visual pathway for RGB-only evaluation.

\paragraph{Video multimodal large language models.}
Multimodal large language models have achieved strong general-purpose visual reasoning~\citep{alayrac2022flamingo,li2023blip2,liu2023llava} and have been extended to video understanding by modeling cross-frame temporal dynamics~\citep{zhang2023videollama,maaz2024video,lin2024videollava,li2026videochat3}. Recent video MLLMs further target fine-grained spatio-temporal tasks including dense video captioning~\citep{sharegpt4video,ma2026omni}, temporal moment grounding~\citep{ren2024timechat,huang2024vtimellm,fan2026groundvts}, reasoning video object segmentation~\citep{bai2024videolisa,sa2va,bao2026reveal}, and embodied spatial reasoning~\citep{vsi,yang2026cambrian}, and have begun serving as backbones for robotic progress evaluation~\citep{liang2026robometer}. However, general video MLLMs are optimized for high-level visual semantics rather than contact-rich physical transitions; TouchMeter augments a causal video MLLM backbone with pretrained interaction tokens and dense event-timing supervision so that semantic understanding is anchored to physical manipulation milestones.

\section{Discussion and Conclusion}
\label{sec:conclusion}

\paragraph{Limitations and future directions.}
\label{sec:limitations}
Optical tactile corpora still cover a narrower range of tasks and embodiments than large-scale RGB manipulation datasets. Where tactile streams are unavailable, TouchMeter relies on normalized gripper-aperture transitions as a scalable event proxy; however, mechanical jaw motion cannot capture every contact nuance, including empty closures, gentle contact on compliant fabrics, slip without jaw displacement, or non-prehensile interactions such as pushing and wiping. Even under the current scarcity of tactile data, bridging optical tactile mechanics with visual semantics inside a shared event-aware framework already yields consistent improvements across RGB-only and visuo-tactile evaluations. Looking ahead, scaling diverse multi-sensor manipulation datasets across broader embodiments, contact modes, and sensor modalities, including force/torque and array-based touch, will reduce reliance on gripper-aperture proxies. Beyond scalar progress rewards, TouchMeter's explicit event localization and countdown outputs also open promising directions for event-triggered replanning, proactive failure recovery, and phase-conditioned visuomotor control.

\paragraph{Conclusion.}
We presented TouchMeter, an event-aware task-progress and reward model that grounds instruction-conditioned robotic evaluation in physical interaction events. By uniting a large-scale heterogeneous manipulation corpus under a shared tactile-and-gripper event supervision framework, pretraining the modality-flexible Tactile Bridge Encoder, and coupling causal task-progress estimation with keyframe localization, time-to-event countdowns, and structured video-analysis supervision, TouchMeter bridges contact-rich sensing with scalable RGB deployment. Frozen TBE features lead all five optical tactile perception benchmarks and UniVTAC policy transfer. Under RGB-only inference, TouchMeter outperforms 4B and 8B baselines on RBM-EVAL, achieving 0.93 ID and 0.95 OOD VOC-last and 0.74 OOD Kendall's $\tau_a$, and reaches 90.77\% Top-1 accuracy on language--video matching, while controlled diagnostics confirm strong visual-spatial grounding, frame-accurate contact localization, continuous event countdowns, and 3.0--3.8$\times$ stronger progress gains from optical touch during low-motion grasps. Finally, progress-based rewards from TouchMeter consistently improve offline and online policy steering across LIBERO and UniVTAC.

{\small\sloppy
\setlength{\bibsep}{0.6pt}
\bibliographystyle{plainnat}
\bibliography{main}
}
\end{document}